\documentclass[10pt,twocolumn,letterpaper]{article}

\usepackage[pagenumbers]{cvpr} % To force page numbers, e.g. for an arXiv version

\usepackage{graphicx}
\usepackage{multirow}
\usepackage[dvipsnames,table]{xcolor}
\usepackage{bm}

\definecolor{TabGreen}{HTML}{087F83}
\definecolor{TabRed}{HTML}{A34F4B}
\newcommand{\g}[1]{%
    \textcolor{TabGreen}{\scriptsize$+$#1}%
}
\newcommand{\rr}[1]{%
    \textcolor{TabRed}{\scriptsize$-$#1}%
}

\newcommand{\refcell}[1]{%
    \cellcolor{gray!15}%
    \shortstack{#1\\[-1pt]\textcolor{gray!70}{\scriptsize Ref.}}%
}

\newcommand{\grouphead}[2]{%
    \shortstack{%
        #1\\[-1pt]
        \textcolor{gray!70}{\scriptsize Ref.: #2}%
    }%
}
\usepackage{pifont}
\usepackage{amsmath}
\usepackage{comment}
\usepackage{makecell}
\usepackage{url}

\newcommand{\cmark}{\ding{51}}
\newcounter{researchquestion}

\usepackage{fvextra}
\usepackage[most]{tcolorbox}
\DeclareTextSymbolDefault{\textquotedbl}{T1}
\usepackage{booktabs}
\usepackage{tabularx}
\usepackage{bibunits}

\definecolor{cvprblue}{rgb}{0.21,0.49,0.74}
\usepackage[pagebackref,breaklinks,colorlinks,allcolors=cvprblue]{hyperref}

\def\confName{CVPR}
\def\confYear{2027}

\title{C2F-GRPO: Coarse-to-Fine Prompt Exploration and Selective Trajectory Projection for Diverse Text-to-Image Generation}
\author{Ren Ohkubo\textsuperscript{1,2} \quad Yuto Shibata\textsuperscript{3} \quad Rintaro Yanagi\textsuperscript{1} \quad Hirokatsu Kataoka\textsuperscript{1,4} \quad Yutaka Satoh\textsuperscript{1,2} \quad\\
\textsuperscript{1}National Institute of Advanced Industrial Science and Technology (AIST) \quad \textsuperscript{2}University of Tsukuba \\ \textsuperscript{3}Keio University \quad \textsuperscript{4}Visual Geometry Group, University of Oxford\\}
\begin{document}
\maketitle

\begin{abstract}
Reinforcement learning-based post-training can improve human preference alignment in text-to-image models but may also concentrate the generation distribution on a narrow set of visual modes. While diversity-aware rewards aim to mitigate this issue, rewards computed from sampled images provide limited learning signals for visual modes that are rarely explored by the current policy. To address this limitation, we propose Coarse-to-Fine GRPO (C2F-GRPO), which expands exploration by replacing selected phrases in the original coarse prompts with more specific descriptions. C2F-GRPO selectively transfers the resulting trajectories to the original-prompt-conditioned policy through reward- and acceptance-rate-weighted forward-KL projection alongside Flow-GRPO updates. To reduce the risk of degrading preference alignment, two reward-based gates retain a fine-grained-prompt trajectory only if its original-prompt reward exceeds both the mean reward of Flow-GRPO rollouts and the reward of its corresponding original-prompt trajectory generated with matched sampling randomness. On Pick-a-Pic, C2F-GRPO improves both generation diversity and human preference alignment over pretrained Stable Diffusion 3.5 Medium. At representative settings, C2F-GRPO outperforms DiverseGRPO in CLIP Vendi (1.849 vs. 1.775), HPSv3 (9.911 vs. 8.852) and PickScore (0.858 vs. 0.854). These results suggest that selectively projecting trajectories discovered through coarse-to-fine prompt exploration can improve generation diversity while preserving human preference alignment without requiring prompt modification at inference time.
\end{abstract} 
    
\begin{figure}[t]
    \centering
    \includegraphics[width=\linewidth]{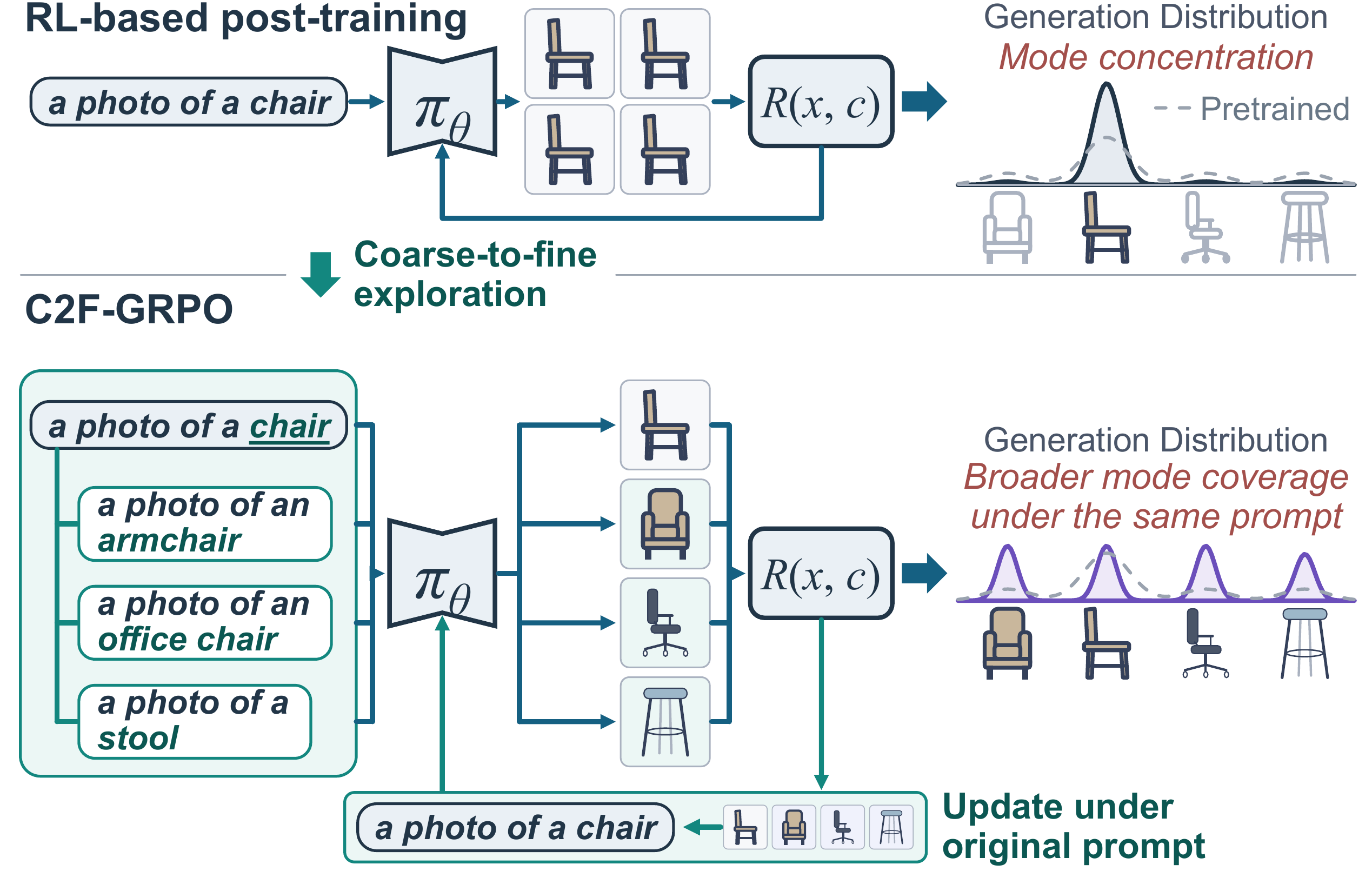}
    \caption{Coarse-to-fine exploration for diverse text-to-image post-training. \textbf{Top}: reward optimization using samples generated from an original prompt can concentrate the distribution on a few visual modes. \textbf{Bottom}: C2F-GRPO explores more specific concepts using fine-grained prompts, such as replacing \emph{chair} with \emph{office chair}, and projects the resulting trajectories to the policy conditioned on the original prompt.}
    \label{fig:fig1}
\end{figure}
\vspace{-4mm}
\section{Introduction}
Reinforcement learning (RL)-based post-training has become a prominent approach to aligning text-to-image models with human preferences~\cite{xue2025dancegrpo,liu2026flow,wu2025qwenimage,cai2025z}. However, optimizing for human preferences can concentrate the generation distribution on a limited set of favored visual modes, thereby reducing diversity among images generated from the same prompt~\cite{jena2025elucidating,kim2025test}. 

Some diversity-aware post-training methods address this problem by designing or modifying reward signals to encourage variation among generated images~\cite{liu2026diversegrpo,chen2026taming}. However, such rewards provide limited direct learning signals for visual modes that are rarely observed in rollouts generated by the current policy. This limitation motivates complementing reward-based optimization with explicit exploration of under-sampled visual modes.

As shown in Fig.~\ref{fig:fig1}, our key idea is to use fine-grained prompts to guide exploration. Specifically, we construct these prompts by replacing selected phrases in the original coarse prompt with more specific descriptions, such as replacing ``chair'' with ``office chair''. During training, these prompts enable the discovery of visual modes that are difficult to reach through sampling from the original prompt.

However, broader exploration does not necessarily yield better samples under the original prompt. In our analysis (Sec.~\ref{sec:motivating_analysis}), fine-grained prompting achieves a higher original-prompt PickScore~\cite{kirstain2023pick} than original-prompt sampling in 34.2\% of 1,250 paired comparisons when both images are evaluated against the original prompt. Overall, it yields a lower score on average. The key challenge is therefore to identify beneficial exploration trajectories and transfer them to the policy conditioned on the original prompt.

To address this challenge, we propose \emph{Coarse-to-Fine GRPO} (C2F-GRPO), which combines on-policy Flow-GRPO~\cite{liu2026flow} updates under the original prompt with selective projection of trajectories generated under fine-grained prompts. To reduce the risk of degrading human preference alignment, C2F-GRPO accepts a proposal trajectory only if its reward under the original prompt exceeds both the mean reward of the Flow-GRPO rollouts and the reward of its original-prompt counterpart generated using matched sampling randomness. In addition, each source's contribution is scaled by its reward and acceptance rate. Importantly, fine-grained prompts are used only during training, and inference requires only the original prompt.

 We evaluate C2F-GRPO by post-training Stable Diffusion 3.5 Medium (SD-3.5)~\cite{esser2024scaling} on Pick-a-Pic~\cite{kirstain2023pick} using PickScore as the optimization reward. Compared with SD-3.5, C2F-GRPO improves both human preference metrics (PickScore and HPSv3) and both diversity metrics (CLIP/DINO Vendi Scores). At representative configurations, C2F-GRPO also outperforms DiverseGRPO~\cite{liu2026diversegrpo} on all four metrics: CLIP Vendi (1.849 vs. 1.775), DINO Vendi (2.985 vs. 2.776), PickScore (0.858 vs. 0.854) and HPSv3 (9.911 vs. 8.852). Moreover,  every evaluated DiverseGRPO configuration is Pareto-dominated by at least one evaluated C2F-GRPO configuration in the PickScore–CLIP Vendi plane. Taken together, these results suggest that selectively incorporating trajectories generated through fine-grained prompting into the learning of the original-prompt-conditioned policy can improve both human preference alignment and generation diversity.

Our contributions are as follows:
\begin{itemize}
    \item \textbf{Coarse-to-Fine Prompt Exploration.}
    We introduce a coarse-to-fine prompt exploration strategy that expands training-time exploration by sampling proposal trajectories under fine-grained prompts, enabling the discovery of visual modes rarely reached through sampling under the original prompts.

    \item \textbf{Selective Trajectory Projection.}
    We propose a selective projection mechanism that incorporates promising trajectories generated under fine-grained prompts into the original-prompt-conditioned policy. Two reward-based gates identify beneficial trajectories, while reward-based trajectory weighting and acceptance-rate-based source weighting control their contributions through weighted forward-KL projection alongside Flow-GRPO updates.

    \item \textbf{Improved preference--diversity trade-offs.}
    Experiments demonstrate favorable preference--diversity combinations relative to the baselines. In particular, at a representative configuration, C2F-GRPO achieves better alignment with human preferences than DiverseGRPO while generating more diverse outputs than SD-3.5.
\end{itemize}

\section{Related Work}

\subsection{Preference Optimization for Text-to-Image Models}
Early work uses human feedback to train reward models for sample selection or fine-tuning of text-to-image models~\cite{lee2023aligning,kirstain2023pick,wu2023humanv1}. DDPO~\cite{black2024training} formulates denoising as a sequential decision process, while DPOK~\cite{fan2023dpok} combines policy-gradient fine-tuning with KL regularization. Diffusion DPO~\cite{wallace2024diffusion} adapts DPO~\cite{rafailov2023direct} to diffusion models, enabling optimization from pairwise preferences without an explicit reward model. Flow-GRPO~\cite{liu2026flow} introduces stochastic sampling for online Group Relative Policy Optimization (GRPO)~\cite{shao2024deepseekmath} of flow-matching models, while DanceGRPO~\cite{xue2025dancegrpo} applies GRPO across diffusion and rectified-flow models. However, preference-based post-training can concentrate the generation distribution on a limited set of visual modes, reducing within-prompt diversity~\cite{jena2025elucidating}. In contrast, C2F-GRPO augments preference optimization with diversity-oriented exploration to improve human preference alignment while mitigating this loss of diversity.

\subsection{Reward--Diversity Trade-offs}
AIG~\cite{jena2025elucidating} and DAS~\cite{kim2025test} address this trade-off through inference-time sampling rather than changing the training objective. In post-training, D$^2$-Align~\cite{chen2026taming} learns directional corrections in the reward model's embedding space to mitigate preference mode collapse. Its evaluation mainly emphasizes generative breadth under diverse explicit instructions. Our work focuses on improving visual diversity under a given original prompt through training-time exploration. DiverseGRPO~\cite{liu2026diversegrpo} combines a creativity bonus based on spectral clustering of same-prompt samples with early-stage Wasserstein regularization. Its diversity reward is computed from samples generated under the original prompt. However, such sample-based diversity rewards provide limited direct learning signals for visual modes that are rarely sampled by the current policy under that prompt. Rather than introducing an additional diversity reward, C2F-GRPO combines fine-grained prompt exploration with selective trajectory projection to promote both generation diversity and human preference alignment.

\subsection{Prompt-based Exploration}
PROMPTIST~\cite{hao2023optimizing} and OPT2I~\cite{manas2024improving} improve generation quality or prompt consistency by optimizing input prompts. Prompt Expansion~\cite{datta2024prompt} generates multiple expanded prompts to increase visual diversity. Beyond inference-time conditioning, PromptRL~\cite{wang2026promptrl} jointly trains a prompt-refining language model and a flow-matching model, updating the image generator under the original or refined prompts used for sampling. Unlike PromptRL, C2F-GRPO uses fine-grained prompts to sample proposal trajectories and selectively projects them to the policy conditioned on the original prompt, rather than optimizing the generator under the exploration prompts.

\section{Preliminaries}\label{sec:preliminaries}
Following Flow-GRPO~\cite{liu2026flow}, we use an
Euler--Maruyama sampler with Gaussian transition densities
$p_\theta(x_{t-1}\mid x_t,c)$ and induced trajectory distribution
$\pi_\theta(\tau\mid c)$, where $\tau=(x_T,\ldots,x_0)$ is a
$T$-step denoising trajectory.
For each prompt $c\sim\mathcal C$, we sample $G$ trajectories $\{\tau^i\}_{i=1}^{G}$ from $\pi_{\theta_{\mathrm{old}}}(\cdot\mid c)$ and assign terminal rewards $R(\tau^i,c):=r(x_0^i,c)$. Let $\mu_c$ and $\sigma_c$ denote the mean and standard deviation of the group rewards $\{R(\tau^i,c)\}_{i=1}^{G}$, respectively. The group-relative advantage is then computed as
\begin{equation}
    \hat A^i=\frac{R(\tau^i,c)-\mu_c}{\sigma_c}.
    \label{eq:group_advantage}
\end{equation}
Using the transition likelihood ratio $\rho_t^i(\theta)= \frac{p_\theta(x_{t-1}^i\mid x_t^i,c)} {p_{\theta_{\mathrm{old}}}(x_{t-1}^i\mid x_t^i,c)}$, the Flow-GRPO loss is defined as
\begin{equation}
\begin{aligned}
&\mathcal L_{\mathrm{Flow\text{-}GRPO}}(\theta)
=-\mathbb E_{c\sim \mathcal{C},\{\tau^i\}_{i=1}^{G}\sim \pi_{\theta_{\mathrm{old}}}(\cdot\mid c)}\Big[
\frac{1}{GT}\sum_{i=1}^{G}\sum_{t=1}^{T} \\
&\quad \min\!\Big(
\rho_t^i(\theta)\hat A^i,\,
\operatorname{clip}\big(\rho_t^i(\theta),1-\epsilon,1+\epsilon\big)
\hat A^i\Big)\Big],
\end{aligned}
\label{eq:flow_grpo_loss}
\end{equation}
where $\epsilon$ is the clipping threshold. The reference-policy KL penalty is separate from this Flow-GRPO loss.
\begin{figure}[t]
    \centering
    \includegraphics[width=0.8\linewidth]{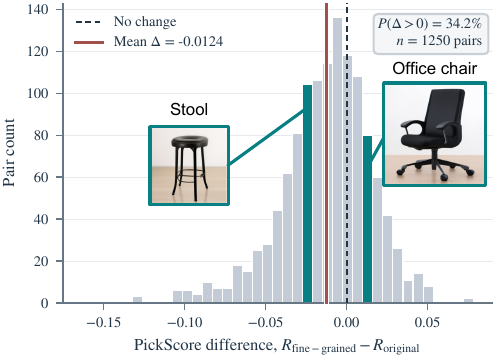}
    \vspace{-3mm}
    \caption{Distribution of PickScore differences between images generated from fine-grained and original prompts, with both images evaluated against the original prompt. Fine-grained prompting achieves a higher PickScore in 34.2\% of 1,250 pairs. Stool and office chair are examples generated using fine-grained prompts.}
    \label{fig:motivating_analysis}
\end{figure}
\section{Motivating Analysis}\label{sec:motivating_analysis}
To investigate whether fine-grained prompting can expose trajectories that are useful under the original prompt, we select ten object classes from GenEval~\cite{ghosh2023geneval} and predefine five candidate fine-grained descriptions for each class using Qwen3.6~\cite{qwen3.6-27b}. Using SD-3.5, we perform paired comparisons between images generated from original prompts of the form ``a photo of a \{class\}'' and their corresponding fine-grained prompts, using the same random seeds. Both images in each pair are evaluated using PickScore conditioned on the original prompt.

As shown in Fig.~\ref{fig:motivating_analysis}, fine-grained prompting yields a higher PickScore under the original prompt than original-prompt sampling in 427 of 1250 paired comparisons (34.2\%). Across all pairs, the mean PickScore difference is $-0.0124$. These results suggest that fine-grained prompting can expose promising trajectories that may be missed by original-prompt sampling, even though it yields lower rewards on average. These mixed outcomes motivate using fine-grained prompts for exploration and selectively projecting promising trajectories to the policy conditioned on the original prompt. 
\begin{figure*}[t]
    \centering
    \includegraphics[width=0.95\textwidth]{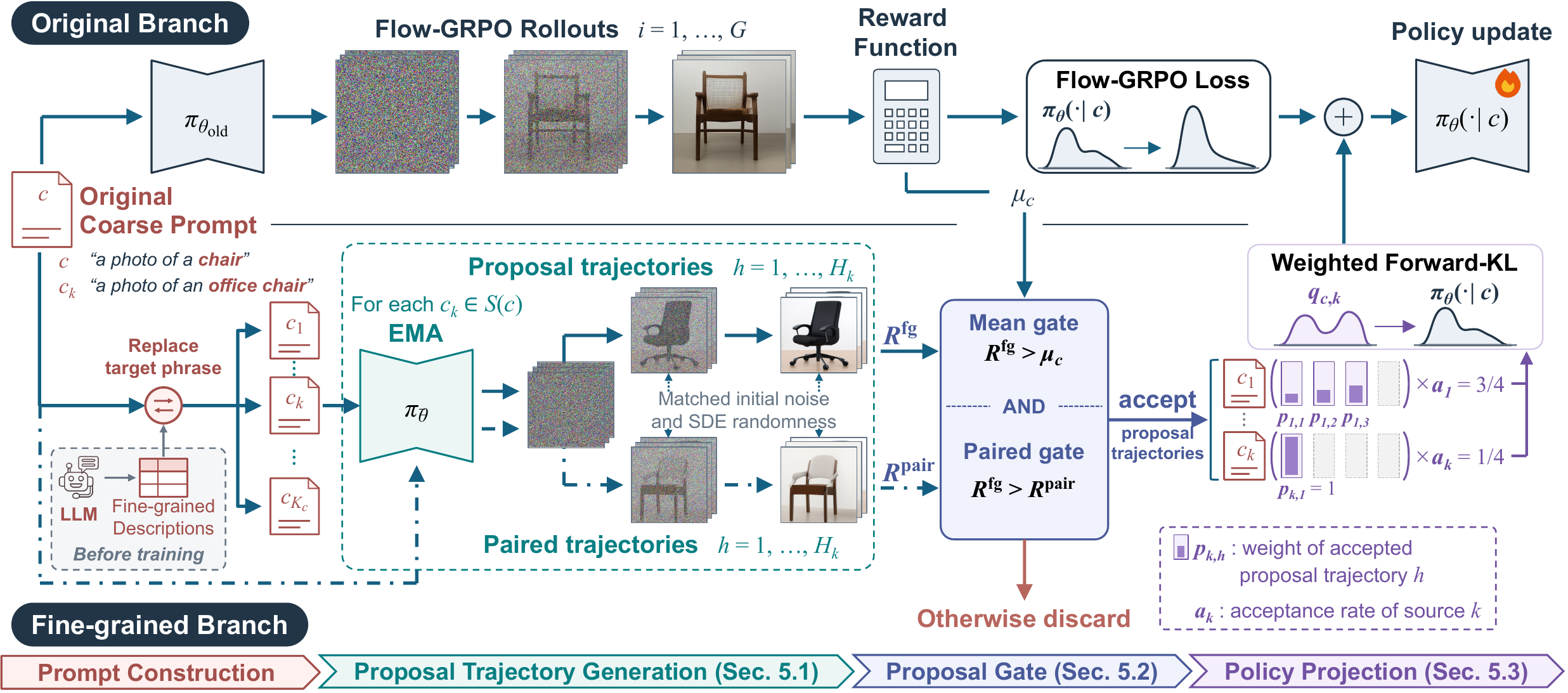}
    \vspace{-0.2mm}
    \caption{Overview of C2F-GRPO. In the original branch, the policy is updated using Flow-GRPO. In the fine-grained branch, proposal trajectories are filtered by mean and paired reward gates, with matched randomness for paired comparisons. Accepted trajectories are transferred to the original-prompt-conditioned policy via reward- and acceptance-rate-weighted forward-KL projection.}
    \label{fig:overview}
\end{figure*}
\vspace{-3mm}
\section{Method}
As shown in Fig.~\ref{fig:overview}, C2F-GRPO combines Flow-GRPO on the original prompt with weighted forward-KL projection of selected fine-grained-prompt trajectories. These selected trajectories contribute only to the projection objective, while the Flow-GRPO objective is computed using Flow-GRPO rollouts.

\subsection{Proposal Trajectory Generation}\label{sec:proposal_generation}
Before training, we use GLiNER2~\cite{zaratiana2025gliner2} to identify candidate phrases in each original prompt and Qwen3.6~\cite{qwen3.6-27b} to filter them for contextual suitability and generate more specific descriptions. During training, we construct fine-grained prompts by replacing a target phrase with a corresponding precomputed description. Let $\mathcal{S}(c)=\{c_1,\ldots,c_{K_c}\}$ denote the resulting fine-grained prompt set, where $K_c=|\mathcal{S}(c)|$ may vary across original prompts. Each fine-grained prompt $c_k$ defines a proposal source. Implementation details of phrase extraction and fine-grained prompt construction are provided in Appendix~\ref{sec:appendix_implementation_detail}. In the following, we consider a fixed original prompt $c$ and suppress explicit dependence on $c$ in auxiliary notation.\par

In the original branch, we sample $G$ trajectories $\{\tau_j^{\mathrm{ori}}\}_{j=1}^{G}$ from the rollout policy $\pi_{\theta_{\mathrm{old}}}(\cdot\mid c)$. In the fine-grained branch, for each $c_k\in\mathcal{S}(c)$, we sample $H_k$ proposal trajectories $\{\tau_{k,h}^{\mathrm{fg}}\}_{h=1}^{H_k}$ from $\pi_{\bar{\theta}}(\cdot\mid c_k)$, where $\bar{\theta}$ denotes an exponential moving average (EMA) of the training-policy parameters $\theta$. Here, $H_k$ denotes the number of proposal trajectories from source $k$, and $H_c=\sum_{k=1}^{K_c}H_k$ is the total number of proposal trajectories per original prompt.

\subsection{Proposal Gate Mechanism}
We evaluate all proposal trajectories using the same reward function $R(\tau,c)$ as for the Flow-GRPO rollouts, always conditioning the reward on the original prompt $c$. For each proposal trajectory $\tau_{k,h}^{\mathrm{fg}}$, we generate a paired trajectory $\tau_{k,h}^{\mathrm{pair}}$ with matched sampling randomness, i.e., using the same EMA policy, initial noise, and SDE random sequence, but condition on $c$ instead of $c_k$. For each source $k$, we define the set of accepted proposal indices as
\begin{equation}\label{eq:gate}
\mathcal{H}_k
=
\{
h:
\underbrace{R(\tau_{k,h}^{\mathrm{fg}},c)>\mu_c}_{\text{mean gate}}
\land
\underbrace{R(\tau_{k,h}^{\mathrm{fg}},c)
>
R(\tau_{k,h}^{\mathrm{pair}},c)}_{\text{paired gate}}
\}.
\end{equation}
The mean gate aims to preserve preference alignment by rejecting proposal trajectories whose rewards do not exceed the mean reward $\mu_c$ of the Flow-GRPO rollouts.
The paired gate assesses whether fine-grained prompting improves the reward under the original prompt compared with original-prompt conditioning under matched sampling randomness. Paired trajectories are used only for selection and do not directly contribute to policy updates.

\subsection{Acceptance-Aware Policy Projection}
\paragraph{Reward weighting and source allocation.}
For each accepted trajectory, we compute its normalized reward advantage relative to the Flow-GRPO rollouts:
\begin{equation}
A_{k,h}^{\mathrm{fg}}
=
\frac{R(\tau_{k,h}^{\mathrm{fg}},c)-\mu_c}{\sigma_c}.
\end{equation}
We then assign reward-based weights within each source:
\begin{equation}\label{eq:reward_weight}
p_{k,h}
=
\frac{
\exp(\operatorname{clip}(A_{k,h}^{\mathrm{fg}},A_{\min},A_{\max})/\eta)
}{
\sum_{j\in\mathcal{H}_k}
\exp(\operatorname{clip}(A_{k,j}^{\mathrm{fg}},A_{\min},A_{\max})/\eta)
},
\quad h\in\mathcal{H}_k,
\end{equation}
where $\eta>0$ is a temperature parameter and $A_{\min}$ and $A_{\max}$ are the advantage-clipping bounds. Within-source normalization would otherwise retain a source's full projection weight even when most of its proposal trajectories are rejected. To avoid concentrating this weight on a small fraction of proposal trajectories, we scale each source's contribution by its acceptance rate $a_k=|\mathcal{H}_k|/H_k$. The resulting total weight is $a_k/K_c$, without redistributing rejected mass across sources. Sources with $\mathcal{H}_k=\emptyset$ are excluded from the projection loss.
\vspace{-0.5mm}
\paragraph{Projection objective.}
Let $q_{c,k}$ denote the normalized population distribution obtained by conditioning EMA proposal trajectories under $c_k$ on both gates and reweighting them by the exponential factor in Eq.~(5). We minimize the source-weighted forward-KL objective:
\begin{equation}\label{eq:kl_projection}
    \mathcal J_{\mathrm{proj}}(\theta;c)
    =
    \frac{1}{K_c}
    \sum_{\substack{k=1\\\mathcal H_k\neq\emptyset}}^{K_c}
    a_k
    D_{\mathrm{KL}}
    \bigl(q_{c,k}\,\|\,\pi_\theta(\cdot\mid c)\bigr).
\end{equation}
With $q_{c,k}$ and $a_k$ fixed during each update, minimizing this objective is equivalent to minimizing the weighted expected negative log-likelihood. Its self-normalized sample approximation using accepted trajectories and weights $p_{k,h}$ is
\begin{equation}\label{eq:projection_loss}
    \widehat{\mathcal L}_{\mathrm{proj}}(\theta;c)
    =
    -\sum_{k=1}^{K_c}
    \frac{a_k}{K_c}
    \sum_{h\in\mathcal H_k}
    p_{k,h}
    \log\pi_\theta\bigl(\tau_{k,h}^{\mathrm{fg}}\mid c\bigr).
\end{equation}
Crucially, although proposal trajectories are sampled under fine-grained prompts $c_k$, their log-likelihoods are evaluated under the current policy conditioned on the original prompt $c$. This encourages the original-prompt policy to cover visual modes discovered through proposal exploration. Finally, we combine the projection loss with the policy loss in Eq.~\eqref{eq:flow_grpo_loss} and minimize
\begin{equation}
    \mathcal L
    =
    \mathcal L_{\mathrm{Flow\text{-}GRPO}}(\theta)
    +
    \lambda(s)\,
    \mathbb E_c
    \bigl[
        \widehat{\mathcal L}_{\mathrm{proj}}(\theta;c)
    \bigr].
\end{equation}
Here, $\lambda(s)$ controls the contribution of the projection loss and is gradually increased using a cosine ramp-up schedule, where $s$ denotes the optimization step. At inference time, the post-trained model using C2F-GRPO generates images directly from the original prompt.

\begin{table}[t]
    \centering
    \setlength{\tabcolsep}{3pt}
    \renewcommand{\arraystretch}{1.13}
    \caption{Experimental results on the Pick-a-Pic. Gray cells indicate the reference value for each metric. Green (improvements) and red (declines) percentages denote $\frac{R-R_\mathrm{Ref.}}{R_\mathrm{Ref.}}\times100$. Ven.: Vendi.}
    \resizebox{\columnwidth}{!}{%
    \begin{tabular}{l|cc|cc}
    \hline

    \multirow{2}{*}{Method}
    & \multicolumn{2}{c|}{
        \grouphead{Diversity$\uparrow$}{SD-3.5}
    }
    & \multicolumn{2}{c}{
        \grouphead{Human Preference$\uparrow$}{SD-3.5}
    }\\

    & CLIP Ven.
    & DINO Ven.
    & PickScore
    & HPSv3\\

    \hline
    SD-3.5
    & \refcell{1.830}
    & \refcell{2.826}
    & \refcell{0.835}
    & \refcell{9.132}\\

    Flow-GRPO
    & \shortstack{1.641\\ \rr{10.328\%}}
    & \shortstack{2.454\\ \rr{13.163\%}}
    & \shortstack{0.865\\ \g{3.593\%}}
    & \shortstack{10.049\\ \g{10.042\%}}\\
    \hline
    
    DiverseGRPO
    & \shortstack{1.775\\ \rr{3.005\%}}
    & \shortstack{2.776\\ \rr{1.769\%}}
    & \shortstack{0.854\\ \g{2.275\%}}
    & \shortstack{8.852\\ \rr{3.066\%}}\\

    %\textbf{FP-GRPO}
    %& \shortstack{1.840\\ \g{0.01}}
    %& \shortstack{2.930\\ \g{0.104}}
    %& \shortstack{0.855\\ \g{0.200}}
    %& \shortstack{9.731\\ \g{0.599}}\\

    \textbf{C2F-GRPO}
    & \shortstack{1.849\\ \g{1.038\%}}
    & \shortstack{2.985\\ \g{5.626\%}}
    & \shortstack{0.858\\ \g{2.754\%}}
    & \shortstack{9.911\\ \g{8.530\%}}\\
    \hline
    \end{tabular}
    }
    \label{tab:main}
\end{table}

\begin{figure}
    \centering
    \includegraphics[width=0.85\linewidth]{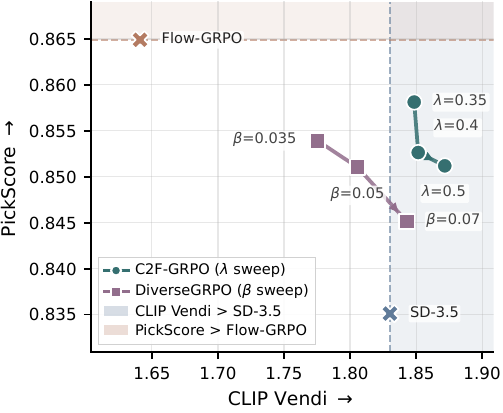}
    \vspace{-3mm}
    \caption{Preference--diversity trade-off under PickScore optimization. We compare C2F-GRPO with varying $\lambda$ and DiverseGRPO with varying $\beta$. Higher values are better on both axes.}
    \label{fig:param_sens}
\end{figure}
\section{Experiments}
We evaluate C2F-GRPO in terms of human preference alignment, within-prompt diversity, and fine-grained concept coverage under original-prompt generation.
\subsection{Experimental Setup}
\paragraph{Training settings.} We fine-tune SD-3.5~\cite{esser2024scaling} with LoRA~\cite{hu2021lora} for 720 optimization steps. Both Flow-GRPO and C2F-GRPO use PickScore as the optimization reward. Following its original formulation, DiverseGRPO\footnote{We reimplemented DiverseGRPO following its published formulation, as an official implementation was unavailable.} optimizes a combination of PickScore and a creativity bonus, whose weighting coefficient is denoted by $\beta$. For all methods, we use a LoRA rank of 32, a scaling factor of 64, a learning rate of $3\times10^{-4}$, and a group size of 12. All methods use 10 denoising steps during training and 40 steps during evaluation, with a classifier-free guidance scale of 4.5. For C2F-GRPO, we sample $H_c=15$ proposal trajectories per original prompt using an EMA policy with decay rate of 0.99. The projection coefficient $\lambda(s)$ is gradually increased to $\lambda$. We use the same Pick-a-Pic training and test splits as in Flow-GRPO~\cite{liu2026flow} for training and evaluation, respectively. Details of training settings are provided in Appendix~\ref{sec:appendix_implementation_detail}.
\vspace{-5mm}
\paragraph{Evaluation settings.}
We evaluate human preference alignment using PickScore~\cite{kirstain2023pick} and HPSv3~\cite{ma2025hpsv3} which is not used as the optimization reward. We measure within-prompt diversity using the Vendi Score~\cite{friedman2022vendi} computed in the feature spaces of CLIP~\cite{radford2021learning} and DINOv2~\cite{oquab2023dinov2}, with higher scores indicating greater diversity. For these metrics, we generate eight images per prompt for each method, compute scores separately for each prompt, and average them across all evaluation prompts.
\begin{figure*}
    \centering
    \includegraphics[width=\linewidth]{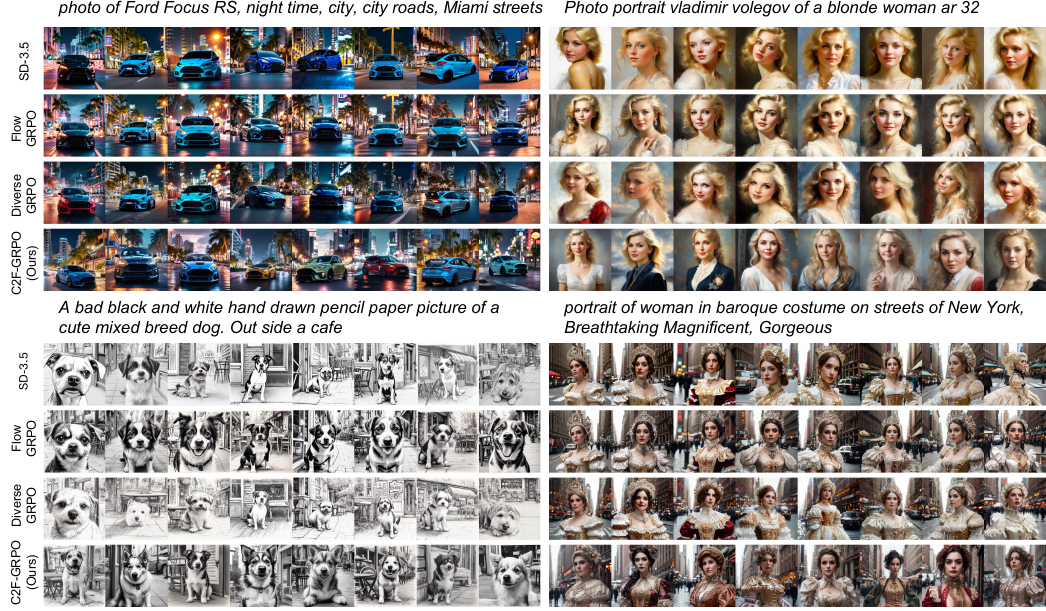}
    \vspace{-2mm}
    \caption{Qualitative comparison of C2F-GRPO against baselines on Pick-a-Pic test prompts. Flow-GRPO produces similar appearances and compositions, while DiverseGRPO partially improves visual diversity. In contrast, C2F-GRPO generates diverse dogs in shape and pose, portraits in hairstyle and clothing, and vehicles in color and viewpoint. }
    \label{fig:generated_results}
\end{figure*}
\begin{figure}[t]
    \centering
    \includegraphics[width=0.75\linewidth]{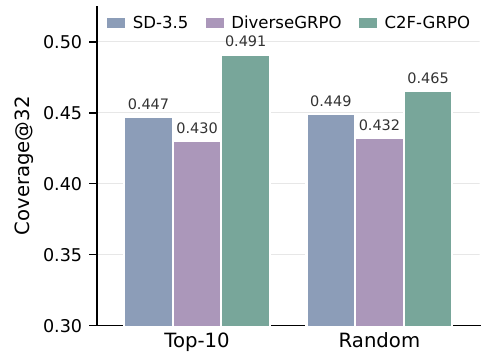}
    \vspace{-3mm}
    \caption{Fine-grained description coverage under original-prompt generation in the Top-10 and Random settings. Coverage@32 is averaged over evaluated prompt–target phrase pairs across five prompt selections. Higher is better.
    }
    \label{fig:fg_coverage}
\end{figure}
\subsection{Main Results}\label{sec:main_results}
\paragraph{Comparison with baselines.}
Table~\ref{tab:main} compares C2F-GRPO with the pretrained SD-3.5, Flow-GRPO, and DiverseGRPO. As representative configurations, we use $\lambda=0.35$ for C2F-GRPO and $\beta=0.035$ for DiverseGRPO. Among the evaluated methods, C2F-GRPO achieves the highest diversity, improving the CLIP and DINO Vendi Scores by 1.038\% and 5.626\%, respectively, compared with pretrained SD-3.5. In terms of human preference alignment, C2F-GRPO improves PickScore and HPSv3 by 2.754\% and 8.530\%, respectively, relative to pretrained SD-3.5, outperforming DiverseGRPO, which shows corresponding changes of 2.275\% and -3.066\%.

These results demonstrate that, at the representative settings, C2F-GRPO achieves better human preference alignment and greater generation diversity than DiverseGRPO.
\vspace{-5mm}
\paragraph{Preference--diversity trade-off.}
Fig.~\ref{fig:param_sens} compares CLIP Vendi Score and PickScore across different values of $\lambda$ for C2F-GRPO and $\beta$ for DiverseGRPO. As $\lambda$ increases from 0.35 to 0.50, C2F-GRPO's CLIP Vendi Score increases from 1.849 to 1.872, while its PickScore decreases from 0.858 to 0.851. All C2F-GRPO configurations achieve higher PickScore and CLIP Vendi Score than SD-3.5, demonstrating that improvements in both metrics are observed across multiple $\lambda$ values. Among the evaluated C2F-GRPO configurations, $\lambda=0.35$ achieves the highest PickScore, whereas $\lambda=0.50$ achieves the highest CLIP Vendi Score, allowing configurations to be selected according to the desired balance.

DiverseGRPO similarly exhibits increasing CLIP Vendi Score and decreasing PickScore as $\beta$ increases. For every evaluated DiverseGRPO configuration, however, at least one evaluated C2F-GRPO configuration achieves higher scores on both metrics. Thus, every evaluated DiverseGRPO configuration is Pareto-dominated by at least one evaluated C2F-GRPO configuration in the PickScore--CLIP Vendi plane.

\vspace{-5mm}
\paragraph{Fine-grained concept coverage.}
We evaluate whether C2F-GRPO broadens the coverage of fine-grained concepts in images generated from the original prompts alone. For each of five prompt-selection seeds, we select 100 eligible test prompts per setting. The Top-10 setting is designed to balance the representation of the ten most frequent target phrases in the training metadata, whereas the Random setting samples eligible test prompts without replacement. All methods use the same evaluation prompts, target phrases, and candidate sets, and generate 32 images per prompt. For each prompt--target phrase pair, Coverage@32 is defined as the fraction of candidate descriptions for which Qwen3-VL-8B~\cite{bai2025qwen3} judges both the target and the corresponding candidate to be present in at least one generated image. We aggregate the five seed-level means, weighted by the number of evaluated prompt--target phrase pairs for each seed. Further evaluation details are provided in Appendix~\ref{sec:appendix_implementation_detail}.

As shown in Fig.~\ref{fig:fg_coverage}, C2F-GRPO achieves the highest Coverage@32 among the evaluated models in both settings. In Top-10, C2F-GRPO achieves 0.491, compared with 0.447 for SD-3.5 and 0.430 for DiverseGRPO. In Random, the corresponding scores are 0.465, 0.449, and 0.432. These results indicate broader coverage of the evaluated fine-grained concepts without inference-time prompt rewriting, consistent with the goal of fine-grained mode projection.
\vspace{-5mm}
\paragraph{Qualitative Results.}\label{sec:generated_results}
Fig.~\ref{fig:generated_results} presents qualitative comparisons of images generated from the same original prompts by baselines and C2F-GRPO. Flow-GRPO tends to produce images with similar object appearances and compositions, while DiverseGRPO partially alleviates this concentration. In contrast, C2F-GRPO exhibits greater variation in object appearance, pose, and composition. For example, C2F-GRPO generates dogs with varied body shapes, facial features, and poses. Its portraits feature different hairstyles and clothing styles, including tailored jackets. Similar variations are observed in vehicle colors and viewpoints. These examples qualitatively illustrate the increased within-prompt diversity achieved by C2F-GRPO without requiring fine-grained prompt rewriting at inference time. Additional results are provided in Appendix~\ref{sec:appendix_generated_results}.

% Preamble
\begin{table}[t]
    \centering
    \setlength{\tabcolsep}{3.5pt}
    \renewcommand{\arraystretch}{1.13}
    \caption{Experimental results on Pick-a-Pic under HPSv2.1 optimization.}
    \resizebox{\columnwidth}{!}{%
    \begin{tabular}{l|cc|cc}
    \hline

    \multirow{2}{*}{Method}
    & \multicolumn{2}{c|}{
        \grouphead{Diversity$\uparrow$}{SD-3.5}
    }
    & \multicolumn{2}{c}{
        \grouphead{Human Preference$\uparrow$}{SD-3.5}
    }\\

    & CLIP Ven.
    & DINO Ven.
    & HPSv2.1
    & HPSv3\\

    \hline
    SD-3.5
    & \refcell{1.830}
    & \refcell{2.826}
    & \refcell{0.295}
    & \refcell{9.132}\\

    Flow-GRPO
    & \shortstack{1.606\\ \rr{12.240\%}}
    & \shortstack{2.394\\ \rr{15.287\%}}
    & \shortstack{0.342\\ \g{15.932\%}}
    & \shortstack{10.502\\ \g{15.002\%}}\\
    \hline
    
    DiverseGRPO
    & \shortstack{1.709\\ \rr{6.612\%}}
    & \shortstack{2.604\\ \rr{7.856\%}}
    & \shortstack{0.330\\ \g{11.864\%}}
    & \shortstack{9.896\\ \g{8.366\%}}\\

    %\textbf{FP-GRPO}
    %& \shortstack{1.794\\ \rr{0.036}}
    %& \shortstack{2.946\\ \g{0.120}}
    %& \shortstack{0.332\\ \g{0.037}}
    %& \shortstack{10.493\\ \g{1.361}}\\

    \textbf{C2F-GRPO}
    & \shortstack{1.778\\ \rr{2.842\%}}
    & \shortstack{2.903\\ \g{2.725\%}}
    & \shortstack{0.338\\ \g{14.576\%}}
    & \shortstack{10.696\\ \g{17.127\%}}\\
    \hline
    \end{tabular}
    }
    \label{tab:hpsv2}
\end{table}

\begin{figure}
    \centering
    \includegraphics[width=0.85\linewidth]{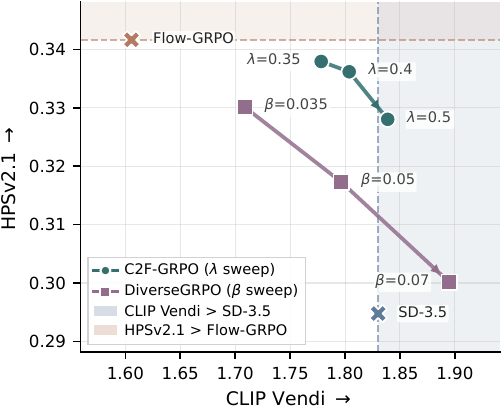}
    \vspace{-3mm}
    \caption{Preference--diversity trade-off under HPSv2.1 optimization. We compare C2F-GRPO with varying $\lambda$ and DiverseGRPO with varying $\beta$ in the HPSv2.1--CLIP Vendi Score plane.}
    \label{fig:hpsv2_param_sens}
\end{figure}
\begin{figure}
    \centering
    \includegraphics[width=0.85\linewidth]{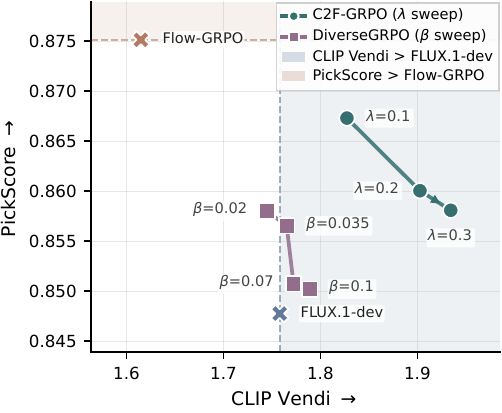}
    \vspace{-3mm}
    \caption{Preference--diversity trade-off under PickScore optimization, using FLUX.1-dev. We compare C2F-GRPO with varying $\lambda$ and DiverseGRPO with varying $\beta$.}
    \label{fig:flux_param_sens}
\end{figure}
\section{Additional Experiments}
We test whether the gains extend to another optimization reward and backbone. We also isolate the effects of proposal selection and weighting and compare against additional original-prompt sampling at a matched rollout budget. Further experimental results are provided in Appendix~\ref{sec:appendix_quantitative}.

\subsection{Optimization with an Alternative Reward}\label{sec:hps}
To examine whether the favorable preference--diversity trade-off
extends beyond PickScore optimization, we conduct additional training experiments using HPSv2.1 \cite{wu2023human} as the optimization reward. Table~\ref{tab:hpsv2} compares the methods using the same representative hyperparameter settings as in the main results. Fig.~\ref{fig:hpsv2_param_sens} further presents results of multiple C2F-GRPO and DiverseGRPO configurations in the CLIP Vendi Score--HPSv2.1 plane.

When optimized with HPSv2.1, C2F-GRPO outperforms SD-3.5 on both preference metrics and DINO Vendi Score, consistent with the results under PickScore optimization. Fig.~\ref{fig:hpsv2_param_sens} also shows that C2F-GRPO with $\lambda=0.40$ outperforms DiverseGRPO with $\beta=0.035$ and 0.05 in both HPSv2.1 and CLIP Vendi Score. DiverseGRPO with $\beta=0.07$ achieves the highest CLIP Vendi Score, but its HPSv2.1 score is 0.300, below all evaluated C2F-GRPO configurations (0.328-0.338). Overall, these results demonstrate that C2F-GRPO maintains favorable preference--diversity trade-offs even when the optimization reward is changed from PickScore to HPSv2.1.

\subsection{Optimization with an Alternative Backbone}\label{sec:flux}
We further evaluate C2F-GRPO on FLUX.1-dev~\cite{black2024flux}
using PickScore as the optimization reward to assess
its effectiveness beyond SD-3.5. Fig.~\ref{fig:flux_param_sens} compares the resulting preference--diversity trade-offs of C2F-GRPO and DiverseGRPO across different hyperparameter settings. All evaluated C2F-GRPO configurations improve both CLIP Vendi Score and PickScore over pretrained FLUX.1-dev. Increasing $\lambda$ from 0.1 to 0.3 raises CLIP Vendi Score from 1.827 to 1.934 while reducing PickScore from 0.867 to 0.858. Moreover, each evaluated C2F-GRPO configuration achieves higher values on both metrics than all evaluated DiverseGRPO configurations. While Flow-GRPO achieves a higher PickScore, C2F-GRPO substantially improves CLIP Vendi Score relative to Flow-GRPO. These results show that favorable preference--diversity combinations are also obtained with a backbone other than SD-3.5. Qualitative comparisons are provided in Appendix~\ref{sec:appendix_generated_results}.
\begin{table}[t]
    \centering
    \setlength{\tabcolsep}{3.5pt}
    \renewcommand{\arraystretch}{1.13}
    \caption{Controlled ablations of trajectory selection and weighting in C2F-GRPO.}
     \resizebox{\columnwidth}{!}{%
    \begin{tabular}{l|c|c}
    \hline
    \multirow{2}{*}{Variant} &  Diversity$\uparrow$ & Human Preference$\uparrow$ \\
     & CLIP Ven. & PickScore \\ \hline
    Uniform source weighting & 1.844 & 0.853 \\
    Count-matched random selection & 1.849 & 0.853 \\
    Uniform within-source weighting & 1.840 & 0.855 \\ \hline
    \textbf{C2F-GRPO} & 1.849 & 0.858 \\
    \hline
    \end{tabular}
    }
    \label{tab:selection_weighting_ablation}
\end{table}

\subsection{Ablation Study}
\paragraph{Effects of trajectory selection and weighting.}
To assess the contributions of trajectory selection and weighting, Table~\ref{tab:selection_weighting_ablation} separately examines proposal trajectory selection and the two levels of weighting, with $\lambda(s)$ ramped up to $0.35$. (i) Uniform source weighting: acceptance-rate-based source weights are replaced with equal weights across sources with accepted proposal trajectories, while preserving the gate-derived total projection weight. (ii) Count-matched random selection: reward-based proposal selection is replaced with random selection at the same per-source acceptance counts, while retaining gate-derived source weights and renormalizing reward weights within the sampled set. (iii) Uniform within-source weighting: reward-based trajectory weights are replaced with equal weights within each accepted set. Details of these controls are provided in Appendix~\ref{sec:appendix_implementation_detail}. Compared with the three variants, C2F-GRPO achieves the highest PickScore (0.858 vs. 0.853, 0.853, and 0.855, respectively). Random selection yields a similar CLIP Vendi Score (1.849), whereas uniform source weighting and uniform within-source weighting yield lower scores (1.844 and 1.840 vs. 1.849). These results demonstrate that reward-based selection improves preference alignment at similar diversity, while the two weighting mechanisms contribute to the observed preference--diversity balance.
\vspace{-5mm}
\paragraph{Comparison at a matched rollout budget.}
C2F-GRPO generates additional proposal and paired trajectories. To examine whether its gains can be reproduced through additional original-prompt sampling, we construct DiverseGRPO + Surplus Rollouts, an extended baseline that retains DiverseGRPO's creativity-reward formulation and structure-aware regularization. This baseline generates the same total number of trajectories as C2F-GRPO, including its proposal and paired trajectories. All baseline trajectories are sampled under the original prompt and used for reward computation, while only a randomly selected subset is used for policy updates. As shown in Table~\ref{tab:rollout_ablation}, C2F-GRPO achieves higher CLIP Vendi Score (1.849 vs. 1.740) and PickScore (0.858 vs. 0.854). These results show that C2F-GRPO provides a more favorable preference--diversity combination than this surplus-rollout baseline. For additional ablation studies, please refer to Appendix~\ref{sec:appendix_ablation}.
\begin{table}[t]
    \centering
    \setlength{\tabcolsep}{3.5pt}
    \renewcommand{\arraystretch}{1.13}
    \caption{Comparison with our surplus-rollout extension of DiverseGRPO at the same total rollout budget as C2F-GRPO. The extended baseline uses all generated trajectories for reward computation and a random subset for policy updates.}
    \begin{tabular}{l|c|c}
    \hline

    \multirow{2}{*}{Method} &  Diversity$\uparrow$ & Human Preference$\uparrow$ \\

    & CLIP Ven. & PickScore \\

    \hline
    \makecell[l]{DiverseGRPO\\+ Surplus Rollouts}
    & 1.740 & 0.854 \\ \hline
    \textbf{C2F-GRPO} & 1.849 & 0.858\\
    \hline
    \end{tabular}
    \label{tab:rollout_ablation}
\end{table}

\section{Conclusion}
In this work, we proposed Coarse-to-Fine GRPO (C2F-GRPO), which expands training-time exploration to mitigate the loss of within-prompt diversity during RL-based post-training of text-to-image models. C2F-GRPO uses fine-grained prompts for exploration and selectively incorporates the resulting trajectories into the original-prompt-conditioned policy through reward-based selection and weighted forward-KL projection. Under PickScore optimization, C2F-GRPO improves both human preference scores and generation diversity over pretrained SD-3.5. Every evaluated DiverseGRPO configuration is Pareto-dominated by at least one evaluated C2F-GRPO configuration in the PickScore--CLIP Vendi plane. Under HPSv2.1 optimization, C2F-GRPO improves DINO Vendi
and both preference metrics over SD-3.5, while on FLUX.1-dev,
it improves both CLIP Vendi and PickScore over the pretrained
model. Furthermore, C2F-GRPO improves the coverage of predefined fine-grained description concepts in images generated from the original prompts without prompt rewriting at inference time. 
{
    \small
    \bibliographystyle{ieeenat_fullname}
    \bibliography{main}
}

\clearpage
\setcounter{page}{1}
\renewcommand{\thepage}{S\arabic{page}}
\maketitlesupplementary
\appendix

\begin{bibunit}[ieeenat_fullname]
% Keep shared citation keys and their PDF destinations local to this bibliography.
\makeatletter
\def\@extra@b@citeb{.supp}
\def\@extra@binfo{.supp}
% backref reads page links from the main auxiliary file.
\let\supplementBackout\Hy@backout
\def\Hy@backout#1{{\let\@auxout\@mainaux\supplementBackout{#1}}}
\makeatother

\section{Implementation Details}\label{sec:appendix_implementation_detail}
\subsection{Fine-Grained Prompt Construction}
As introduced in Sec.~\ref{sec:proposal_generation}, we construct fine-grained prompts through a four-stage automated pipeline before training. Here, we provide the implementation details of each stage.

\paragraph{Candidate phrase extraction.}
Following Flow-GRPO~\cite{liu2026flow}, we use the Pick-a-Pic~\cite{kirstain2023pick} training split consisting of 25,432 prompts. We first apply GLiNER2~\cite{zaratiana2025gliner2} to extract candidate phrases corresponding to main and secondary visual objects. We retain candidates with confidence scores of at least 0.3, excluding those overlapping with named entities detected with confidence scores of at least 0.8.

\paragraph{Visual subject filtering.}
For each original prompt $c$, we provide Qwen3.6-27B~\cite{qwen3.6-27b} with the original text-to-image prompt $c$ and up to 12 candidate phrases extracted by GLiNER2, prioritizing main objects. The model retains phrases representing concrete visual subjects in the context of $c$ and rejects irrelevant candidates. The retained phrases serve as target phrases for prompt replacement. We obtain target classes by converting these phrases to lowercase and removing redundant whitespace, and then remove duplicate classes.

\paragraph{Semantic axis inference.}
For each unique target class, we use an LLM to infer up to three semantic axes along which visually distinguishable subtypes can be defined, such as age group. The model receives only the target class name, without the original prompt $c$, allowing the inferred axes to be reused across prompts sharing the same target class. These axes guide the generation of fine-grained descriptions in the next stage.

\paragraph{Fine-grained description generation.}
Given a target class and its semantic axes, the same LLM generates up to five visually distinguishable subtypes of the class. Each subtype must be a valid specialization of the target class, and candidates are distributed across the semantic axes when possible. For each subtype, the model produces a replacement noun phrase, including an article where appropriate. We use these replacement phrases as fine-grained descriptions for the corresponding target phrases. This generation is performed at the class level without conditioning on the original prompt.

For the main experiments, we use Qwen3.6-27B for semantic axis inference and fine-grained description generation. In the ablation study in Appendix~\ref{sec:llm_ablation}, we instead use Gemma4-31B~\cite{gemmateam2026gemma4} for these two stages while retaining the same construction procedure.

Finally, we associate the generated fine-grained descriptions with their target phrases and original prompts. During training, a fine-grained prompt $c_k$ is constructed by replacing one target phrase in $c$ with its corresponding precomputed description, leaving the remaining text unchanged. Each resulting prompt defines a separate proposal source, so the number of sources $K_c$ varies across original prompts. The prompts and label definitions used for candidate extraction, visual subject filtering, semantic axis inference, and fine-grained description generation are provided in Table~\ref{tab:gliner2_labels} and Fig.~\ref{fig:visual_subject_filtering_prompt}--\ref{fig:fg_description_prompt}.

\subsection{Fine-grained concept coverage}
\label{app:coverage}
For each of five prompt-selection seeds, we select 100 eligible Pick-a-Pic test prompts per setting. In the Top-10 setting, we identify the ten most frequent target phrases in the training metadata after normalization into target classes. We balance class representation by iteratively selecting prompts containing the least represented class and updating the counts of all Top-10 classes in each selected prompt. In the Random setting, we uniformly sample test prompts without replacement. For a given setting and seed, every method receives the same original prompts, and the evaluation uses the same target phrases and candidate descriptions. Each method generates $N=32$ images for each original prompt.

\paragraph{Scoring a prompt--target pair.}
Let $u=(c,t)$ be an evaluated prompt $c$ and target phrase $t$, and let $D_u$ be its nonempty set of candidate descriptions. For candidate $d\in D_u$, let $J_{u,d}(x_0)=1$ when Qwen3-VL-8B~\cite{bai2025qwen3} judges that image $x_0$ contains both the target $t$ and the candidate $d$, and let it be zero otherwise. Given the images $x^1_0,\ldots,x^N_0$ generated from $c$, we compute
\begin{equation}
 C_N(u)=\frac{1}{|D_u|}\sum_{d\in D_u}
                  \max_{1\leq i\leq N}J_{u,d}(x^i_0).
 \label{eq:c2f_pair_coverage}
\end{equation}
Both conditions must hold in the same image. Once a candidate has been observed, further images depicting that candidate do not increase its contribution.

\paragraph{Aggregation across prompt selections.}
For one setting, let $U_\ell$ be the collection of evaluated prompt--target pairs for the $\ell$-th prompt-selection seed, and let $\bar C_\ell=|U_\ell|^{-1} \sum_{u\in U_\ell} C_{32}(u)$. Fig.~\ref{fig:fg_coverage} reports
\begin{equation}
 \mathrm{Coverage@32}
   = \frac{\sum_{\ell=1}^{5}|U_\ell|\,\bar C_\ell}
          {\sum_{\ell=1}^{5}|U_\ell|}.
 \label{eq:c2f_aggregate_coverage}
\end{equation}
The averaging unit is a prompt--target pair. In particular, a pair with more candidate descriptions still contributes one pair-level score. Top-10 setting and Random setting are aggregated separately.

\begin{table}[t]
    \centering
    \small
    \setlength{\tabcolsep}{8pt}
    \caption{Flow-GRPO training hyperparameters for SD-3.5
    with PickScore or HPSv2.1 rewards and FLUX.1-dev
    with PickScore.}\label{tab:flowgrpo_setting}
    \resizebox{\columnwidth}{!}{%
    \begin{tabular}{@{}lccc@{}}
        \toprule
        Hyperparameter
        & \shortstack{SD-3.5\\Sec.~\ref{sec:main_results}}
        & \shortstack{SD-3.5\\Sec.~\ref{sec:hps}}
        & \shortstack{FLUX.1-dev\\Sec.~\ref{sec:flux}} \\
        \midrule
        Optimization steps
        & 720 & 720 & 720 \\
        Learning rate
        & $3\times10^{-4}$ & $3\times10^{-4}$ & $3\times10^{-4}$ \\
        Seed
        & 42 & 42 & 42 \\
        LoRA rank
        & 32 & 32 & 32 \\
        LoRA scaling factor
        & 64 & 64 & 64 \\
        Trajectories per prompt $G$
        & 12 & 12 & 12 \\
        Preference Reward
        & PickScore & HPSv2.1 & PickScore \\
        KL weight
        & 0.01 & 0.01 & 0.01 \\
        PPO clipping threshold $\epsilon_{\mathrm{clip}}$
        & $1\times10^{-4}$ & $1\times10^{-4}$ &$1\times10^{-4}$ \\
        Mixed Precision & fp16 & fp16 & bf16 \\
        Training denoising steps
        & 10 & 10 & 6 \\
        Evaluation EMA weight decay & 0.9 & 0.9 & 0.9 \\
        Optimizer & AdamW & AdamW & AdamW \\
        Optimizer weight decay & $1\times10^{-4}$ & $1\times10^{-4}$ & $1\times10^{-4}$ \\ 
        Evaluation denoising steps
        & 40 & 40 & 28 \\
        Classifier-free guidance scale
        & 4.5 & 4.5 & 3.5 \\
        Training resolution
        & $512\times512$ & $512\times512$ & $512\times512$ \\
        \bottomrule
    \end{tabular}
    }
\end{table}
\begin{table}[t]
    \centering
    \small
    \setlength{\tabcolsep}{8pt}
    \caption{DiverseGRPO training hyperparameters for SD-3.5
    with PickScore or HPSv2.1 and FLUX.1-dev with PickScore.}
    \label{tab:diversegrpo_setting}
    \resizebox{\columnwidth}{!}{%
    \begin{tabular}{@{}lccc@{}}
        \toprule
        Hyperparameter
        & \shortstack{SD-3.5\\Sec.~\ref{sec:main_results}}
        & \shortstack{SD-3.5\\Sec.~\ref{sec:hps}}
        & \shortstack{FLUX.1-dev\\Sec.~\ref{sec:flux}} \\
        \midrule
        Optimization steps
        & 720 & 720 & 720 \\
        Learning rate
        & $3\times10^{-4}$ & $3\times10^{-4}$ & $3\times10^{-4}$ \\
        Seed
        & 42 & 42 & 42 \\
        LoRA rank
        & 32 & 32 & 32 \\
        LoRA scaling factor
        & 64 & 64 & 64 \\
        Trajectories per prompt $G$
        & 12 & 12 & 12 \\
        Preference reward
        & PickScore & HPSv2.1 & PickScore \\
        PPO clipping threshold $\epsilon_{\mathrm{clip}}$
        & $1\times10^{-4}$ & $1\times10^{-4}$ & $1\times10^{-4}$ \\
        Mixed Precision & fp16 & fp16 & bf16 \\    
        Training denoising steps
        & 10 & 10 & 6 \\
        Evaluation EMA weight decay & 0.9 & 0.9 & 0.9 \\
        Optimizer & AdamW & AdamW & AdamW \\
        Optimizer weight decay & $1\times10^{-4}$ & $1\times10^{-4}$ & $1\times10^{-4}$ \\ 
        Evaluation denoising steps
        & 40 & 40 & 28 \\
        Classifier-free guidance scale
        & 4.5 & 4.5 & 3.5 \\
        Training resolution
        & $512\times512$ & $512\times512$ & $512\times512$ \\
        \midrule
        Diversity reward & Creativity bonus & Creativity bonus & Creativity bonus \\
        Creativity scorer
        & DreamSim\cite{fu2023dreamsim} & DreamSim & DreamSim \\
        Number of clusters
        & 5 & 5 & 5 \\
        Structure-regularization steps
        & 4 & 4 & 4 \\
        Structure-regularization weight
        & 0.01 & 0.01 & 0.01 \\
        \bottomrule
    \end{tabular}%
    }
\end{table}
\begin{table}[t]
    \centering
    \small
    \setlength{\tabcolsep}{8pt}
    \caption{C2F-GRPO training hyperparameters for SD-3.5
    with PickScore or HPSv2.1 and FLUX.1-dev with PickScore.}
    \label{tab:c2f_setting}
    \resizebox{\columnwidth}{!}{%
    \begin{tabular}{@{}lccc@{}}
        \toprule
        Hyperparameter
        & \shortstack{SD-3.5\\Sec.~\ref{sec:main_results}}
        & \shortstack{SD-3.5\\Sec.~\ref{sec:hps}}
        & \shortstack{FLUX.1-dev\\Sec.~\ref{sec:flux}} \\
        \midrule
        Optimization steps
        & 720 & 720 & 720 \\
        Learning rate
        & $3\times10^{-4}$ & $3\times10^{-4}$ & $3\times10^{-4}$ \\
        Seed
        & 42 & 42 & 42 \\
        LoRA rank
        & 32 & 32 & 32 \\
        LoRA scaling factor
        & 64 & 64 & 64 \\
        Trajectories per prompt $G$
        & 12 & 12 & 12 \\
        Preference reward
        & PickScore & HPSv2.1 & PickScore \\
        PPO clipping threshold $\epsilon_{\mathrm{clip}}$
        & $1\times10^{-4}$ & $1\times10^{-4}$ & $1\times10^{-4}$ \\
        Mixed Precision & fp16 & fp16 & bf16 \\    
        Training denoising steps
        & 10 & 10 & 6 \\
        Evaluation EMA weight decay & 0.9 & 0.9 & 0.9 \\
        Optimizer & AdamW & AdamW & AdamW \\
        Optimizer weight decay & $1\times10^{-4}$ & $1\times10^{-4}$ & $1\times10^{-4}$ \\ 
        Evaluation denoising steps
        & 40 & 40 & 28 \\
        Classifier-free guidance scale
        & 4.5 & 4.5 & 3.5 \\
        Training resolution
        & $512\times512$ & $512\times512$ & $512\times512$ \\
        \midrule
        Proposal trajectories per prompt $H_c$
        & 15 & 15 & 15 \\
        Proposal-policy EMA decay
        & 0.99 & 0.99 & 0.99 \\
        Advantage clipping bounds $(A_{\min}, A_{\max})$
        & (-5,5) & (-5,5) & (-5,5) \\
        Weighting temperature $\eta$
        & 1 & 1 & 1 \\
        \bottomrule
    \end{tabular}%
    }
\end{table}

\subsection{Training and Evaluation Settings}
Tables~\ref{tab:flowgrpo_setting}--\ref{tab:c2f_setting} give the settings for Flow-GRPO, DiverseGRPO~\cite{liu2026diversegrpo}, and C2F-GRPO. We use the Pick-a-Pic training and test splits from Flow-GRPO~\cite{liu2026flow}. In C2F-GRPO, the evaluation EMA has decay $0.9$. The EMA used to sample a fine-grained proposal and its paired original-prompt trajectory has decay $0.99$. Within a pair, the two trajectories share their initial noise and the sequence of SDE noise draws. The $G$ original-prompt rollouts used for the Flow-GRPO update provide the reference mean and standard deviation for the proposal advantages.

For the preference and Vendi Score~\cite{friedman2022vendi} results, we generate eight images per test prompt. We average image-level preference scores within each prompt and then average over prompts. For the Vendi Scores, we use CLIP ViT-L/14~\cite{radford2021learning} (\texttt{openai/clip-vit-large-patch14}) and DINOv2-L~\cite{oquab2023dinov2} (\texttt{facebook/dinov2-large}) as feature extractors. We compute each Vendi Score from the eight image features within a prompt and then average the scores across prompts.

\paragraph{DiverseGRPO settings.}
Following DiverseGRPO, we combine the preference reward with a creativity bonus to encourage generation diversity. The creativity bonus is computed using DreamSim~\cite{fu2023dreamsim} as the similarity scorer, with the number of clusters set to five. We apply structure-aware regularization to the first four denoising steps, following the setting specified in the original DiverseGRPO paper, and set its weight to 0.01. These settings are shared across all backbone and reward configurations, while the preference reward is set to PickScore~\cite{kirstain2023pick} or HPSv2.1~\cite{wu2023human} depending on the experiment. The remaining training and evaluation settings are aligned with those of Flow-GRPO for the corresponding backbone.

\subsection{Details of Controlled Selection and Weighting Ablations}
For all variants in Table~\ref{tab:selection_weighting_ablation}, the projection coefficient follows a cosine ramp to $\lambda=0.35$. For a given prompt $c$, let $|\mathcal H_k|$ be the number of proposals from source $k$ that pass both gates, out of $H_k$ proposals. The full method assigns source $k$ a weight $w_k=|\mathcal{H}_k|/(K_c H_k)$, where $K_c$ is the number of proposal sources. Write $I=\{k:|\mathcal{H}_k|>0\}$ and $W=\sum_{k\in I} w_k$ for the nonempty sources and their total weight. Each variant computes these quantities from its own proposals at each update. If $I$ is empty, the projection term for $c$ is zero.
\paragraph{Uniform source weighting.}
We assign each nonempty source an equal share $W/|I|$ of the total projection weight $W$. The accepted trajectories and their within-source weights are unchanged. This variant tests whether using source acceptance rates to allocate projection weight across sources improves performance.
\paragraph{Count-matched random selection.}
For each source $k \in I$, we sample $|\mathcal{H}_k|$ trajectories uniformly without replacement from its $H_k$ proposals. We retain the gate-derived count $|\mathcal{H}_k|$ and source weight $w_k$ and renormalize the reward-based weights over the sampled set. This variant tests whether using the mean and paired gate criteria to decide which trajectories to project improves performance.
\paragraph{Uniform within-source weighting.}
We retain each source's accepted set $\mathcal{H}_k$ and weight $w_k$ and assign every accepted trajectory the same within-source weight $1/|\mathcal{H}_k|$. This variant tests whether using reward advantages to weight accepted trajectories within each source improves performance.

\section{Additional Quantitative Results}\label{sec:appendix_quantitative}
\begin{table}[t]
    \centering
    \setlength{\tabcolsep}{3.5pt}
    \renewcommand{\arraystretch}{1.13}
    \caption{
        Effects of inference-time prompt rewriting.
        Checkmarks indicate rewriting; dashes indicate
        generation from the original prompt.
    }
    \label{tab:inference_rewriting}
    \resizebox{\columnwidth}{!}{%
    \begin{tabular}{@{}l|c|cc|c@{}}
        \hline
        \multirow{2}{*}{Method}
        & \multirow{2}{*}{\shortstack{Prompt\\rewriting}}
        & \multicolumn{2}{c|}{Diversity$\uparrow$}
        & \shortstack{Human\\Preference$\uparrow$} \\
        & & CLIP Ven. & DINO Ven. & PickScore \\
        \hline
        SD-3.5
        & -- & 1.830 & 2.826 & 0.835 \\
        \hline
        \multirow{2}{*}{Flow-GRPO}
        & --     & 1.641 & 2.454 & 0.865 \\
        & \cmark & 1.838 & 3.372 & 0.849 \\
        \hline
        \multirow{2}{*}{\textbf{C2F-GRPO}}
        & --     & 1.849 & 2.985 & 0.858 \\
        & \cmark & 1.964 & 3.648 & 0.846 \\
        \hline
    \end{tabular}
    }
\end{table}
% Preamble
\begin{table}[t]
    \centering
    \setlength{\tabcolsep}{3.5pt}
    \renewcommand{\arraystretch}{1.13}
    \caption{Comparison with reward correction on Pick-a-Pic. We extend the comparison in Table~\ref{tab:hpsv2} by including Flow-GRPO trained with HPSv2.1 corrected by D$^2$-Align.}\label{tab:hpsv2_d2_align}
    \resizebox{\columnwidth}{!}{%
    \begin{tabular}{l|cc|cc}
    \hline

    \multirow{2}{*}{Method}
    & \multicolumn{2}{c|}{
        \grouphead{Diversity$\uparrow$}{SD-3.5}
    }
    & \multicolumn{2}{c}{
        \grouphead{Human Preference$\uparrow$}{SD-3.5}
    }\\

    & CLIP Ven.
    & DINO Ven.
    & HPSv2.1
    & HPSv3\\

    \hline
    SD-3.5
    & \refcell{1.830}
    & \refcell{2.826}
    & \refcell{0.295}
    & \refcell{9.132}\\

    Flow-GRPO
    & \shortstack{1.606\\ \rr{12.240\%}}
    & \shortstack{2.394\\ \rr{15.287\%}}
    & \shortstack{0.342\\ \g{15.932\%}}
    & \shortstack{10.502\\ \g{15.002\%}}\\
    \hline
    
    Flow-GRPO+D$^2$-align
    & \shortstack{1.623\\ \rr{11.311\%}}
    & \shortstack{2.417\\ \rr{14.473\%}}
    & \shortstack{0.333\\ \g{12.881\%}}
    & \shortstack{10.209\\ \g{11.794\%}}\\
    
    DiverseGRPO
    & \shortstack{1.709\\ \rr{6.612\%}}
    & \shortstack{2.604\\ \rr{7.856\%}}
    & \shortstack{0.330\\ \g{11.864\%}}
    & \shortstack{9.896\\ \g{8.366\%}}\\

    %\textbf{FP-GRPO}
    %& \shortstack{1.794\\ \rr{0.036}}
    %& \shortstack{2.946\\ \g{0.120}}
    %& \shortstack{0.332\\ \g{0.037}}
    %& \shortstack{10.493\\ \g{1.361}}\\

    \textbf{C2F-GRPO}
    & \shortstack{1.778\\ \rr{2.842\%}}
    & \shortstack{2.903\\ \g{2.725\%}}
    & \shortstack{0.338\\ \g{14.576\%}}
    & \shortstack{10.696\\ \g{17.127\%}}\\
    \hline
    \end{tabular}
    }
    
\end{table}

\begin{table}[t]
    \centering
    \setlength{\tabcolsep}{3.5pt}
    \renewcommand{\arraystretch}{1.13}
    \caption{Cross-dataset evaluation on the HPDv2 Benchmark. SD-3.5 models post-trained on Pick-a-Pic using PickScore as the preference reward are evaluated on HPDv2 benchmark prompts.}
    \resizebox{\columnwidth}{!}{%
    \begin{tabular}{l|cc|cc}
    \hline

    \multirow{2}{*}{Method}
    & \multicolumn{2}{c|}{
        \grouphead{Diversity$\uparrow$}{SD-3.5}
    }
    & \multicolumn{2}{c}{
        \grouphead{Human Preference$\uparrow$}{SD-3.5}
    }\\

    & CLIP Ven.
    & DINO Ven.
    & PickScore
    & HPSv3\\

    \hline
    SD-3.5
    & \refcell{1.776}
    & \refcell{2.808}
    & \refcell{0.862}
    & \refcell{11.756}\\

    Flow-GRPO
    & \shortstack{1.595\\ \rr{10.191\%}}
    & \shortstack{2.471\\ \rr{12.001\%}}
    & \shortstack{0.892\\ \g{3.480\%}}
    & \shortstack{13.352\\ \g{13.576\%}}\\
    \hline
    
    DiverseGRPO
    & \shortstack{1.708\\ \rr{3.829\%}}
    & \shortstack{2.751\\ \rr{2.03\%}}
    & \shortstack{0.882\\ \g{2.32\%}}
    & \shortstack{11.581\\ \rr{1.489\%}}\\
    
    \textbf{C2F-GRPO}
    & \shortstack{1.780\\ \g{0.225\%}}
    & \shortstack{2.956\\ \g{5.271\%}}
    & \shortstack{0.886\\ \g{2.784\%}}
    & \shortstack{13.079\\ \g{11.254\%}}\\
    \hline
    \end{tabular}
    }
    \label{tab:hpsv2_dataset}
\end{table}

\subsection{Effects of Inference-time Prompt Rewriting}
To examine whether C2F-GRPO can achieve a favorable preference--diversity balance without relying on inference-time prompt rewriting, we compare Flow-GRPO and C2F-GRPO with and without prompt rewriting using Qwen3-VL-8B~\cite{bai2025qwen3}. For each test prompt, we instruct Qwen3-VL-8B to generate eight rewritten prompts and generate one image from each rewritten prompt. The instruction used for prompt rewriting is shown in Fig.~\ref{fig:rewrite_prompt}. All other inference and evaluation settings are identical to those in Table~\ref{tab:main}. As shown in Table~\ref{tab:inference_rewriting}, without rewriting, C2F-GRPO achieves a higher CLIP Vendi Score (1.849 vs. 1.838) and PickScore (0.858 vs. 0.849) than Flow-GRPO with rewriting, although its DINO Vendi Score is lower (2.985 vs. 3.372). Applying rewriting to C2F-GRPO further increases both CLIP and DINO Vendi Scores from 1.849 to 1.964 and from 2.985 to 3.648, respectively, while reducing PickScore from 0.858 to 0.846. These results demonstrate that C2F-GRPO achieves a favorable preference--diversity balance without requiring inference-time prompt modification. Furthermore, prompt rewriting can be combined with C2F-GRPO to further enhance generation diversity, at the cost of reduced preference alignment.

\subsection{Comparison with Reward Correction}
To investigate whether the preference--diversity improvements of C2F-GRPO can be achieved through reward correction rather than training-time exploration, we compare C2F-GRPO with Flow-GRPO using D$^2$-Align~\cite{chen2026taming}. Following D$^2$-Align, we learn a directional correction for HPSv2.1 using the Pick-a-Pic training split for 3,000 optimization steps. We then apply the corrected reward to Flow-GRPO post-training of pretrained SD-3.5~\cite{esser2024scaling} and evaluate the resulting model on the Pick-a-Pic test split.

\begin{figure}
    \centering
    \includegraphics[width=\linewidth]{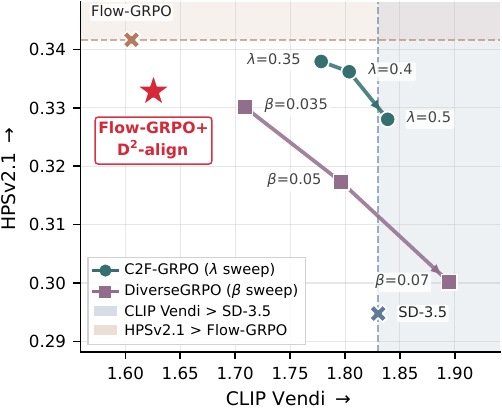}
    \caption{Preference--diversity trade-off under HPSv2.1 optimization. We compare C2F-GRPO with varying $\lambda$, DiverseGRPO with varying $\beta$ and Flow-GRPO+$D^2$-align in the HPSv2.1--CLIP Vendi Score plane.}
    \label{fig:d2_align_sens}
\end{figure}

As shown in Table~\ref{tab:hpsv2_d2_align}, applying D$^2$-Align to Flow-GRPO slightly improves CLIP Vendi Score (1.606 to 1.623) and DINO Vendi Score (2.394 to 2.417), while reducing HPSv2.1 (0.342 to 0.333) and HPSv3~\cite{ma2025hpsv3} (10.502 to 10.209). In contrast, C2F-GRPO with $\lambda=0.35$ outperforms Flow-GRPO with D$^2$-Align across all four metrics, achieving higher CLIP Vendi Score (1.778 vs. 1.623), DINO Vendi Score (2.903 vs. 2.417), HPSv2.1 (0.338 vs. 0.333), and HPSv3 (10.696 vs. 10.209). Furthermore, Fig.~\ref{fig:d2_align_sens} shows that C2F-GRPO with $\lambda=0.40$ also achieves higher HPSv2.1 and CLIP Vendi Score than Flow-GRPO with D$^2$-Align.

These results suggest that C2F-GRPO achieves a more favorable preference--diversity balance than reward correction alone in this setting. This supports the effectiveness of fine-grained prompt exploration and selective trajectory projection as an alternative approach to mitigating diversity loss without modifying the reward signal.

\subsection{Cross-Dataset Evaluation on the HPDv2 Benchmark}
To investigate whether the preference--diversity improvements of C2F-GRPO generalize beyond the Pick-a-Pic evaluation prompts, we additionally evaluate models trained on the Pick-a-Pic training split using the 3,200 prompts from the HPDv2 Benchmark~\cite{wu2023human}. We use SD-3.5 models optimized with PickScore and evaluate generation diversity using CLIP and DINO Vendi Scores and human preference alignment using PickScore and HPSv3.

As shown in Table~\ref{tab:hpsv2_dataset}, C2F-GRPO achieves higher CLIP Vendi Score (1.780 vs. 1.776), DINO Vendi Score (2.956 vs. 2.808), PickScore (0.886 vs. 0.862), and HPSv3 (13.079 vs. 11.756) than pretrained SD-3.5. Furthermore, C2F-GRPO outperforms DiverseGRPO across all four metrics. 

These results suggest that C2F-GRPO maintains a favorable preference--diversity balance on evaluation prompts beyond Pick-a-Pic, demonstrating the effectiveness of the proposed approach across different prompt distributions without additional post-training.

\begin{figure}
    \centering
    \includegraphics[width=\linewidth]{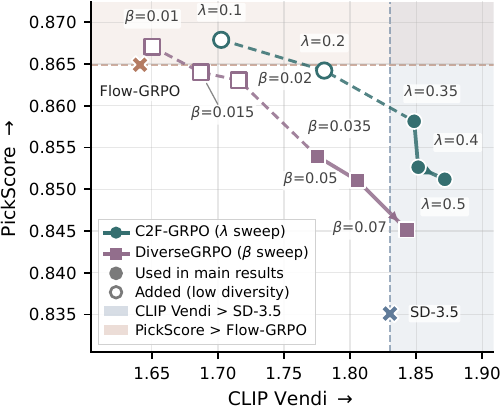}
    \caption{Preference--diversity trade-off under PickScore optimization with an extended hyperparameter sweep. We compare C2F-GRPO with varying projection coefficients $\lambda$ and DiverseGRPO with varying creativity-bonus weights $\beta$, including weaker diversity-preserving settings closer to Flow-GRPO. Higher values are better on both axes.}
    \label{fig:weaker_diversity_tradeoff}
\end{figure}

\subsection{Effect of Weaker Diversity-Preserving Settings}
The main comparison (Sec.~\ref{sec:main_results}) uses pretrained SD-3.5 as a reference to assess how much of its output diversity is retained after reward optimization. Here, we compare the two methods in a higher-preference regime, where their diversity levels approach that of Flow-GRPO. 

As shown in Fig.~\ref{fig:weaker_diversity_tradeoff}, reducing the diversity-preserving coefficients increases PickScore while decreasing CLIP Vendi Score for both methods. Notably, C2F-GRPO with $\lambda=0.1$ achieves a CLIP Vendi Score of 1.702 and a PickScore of 0.868, outperforming Flow-GRPO (1.641 and 0.865, respectively) on both metrics. In comparison, DiverseGRPO with $\beta=0.01$ achieves a CLIP Vendi Score of 1.650 and a PickScore of 0.867. Thus, C2F-GRPO achieves higher diversity while maintaining a comparable preference score in this high-preference regime.

Furthermore, even with the extended hyperparameter range, every evaluated DiverseGRPO configuration is Pareto-dominated by at least one C2F-GRPO configuration in the PickScore--CLIP Vendi plane. These results indicate that the favorable preference--diversity trade-offs of C2F-GRPO are not limited to settings that preserve the diversity of pretrained SD-3.5, but also extend to weaker diversity-preserving settings closer to Flow-GRPO.

\section{Additional Ablation Studies}\label{sec:appendix_ablation}
\subsection{Effect of the Number of Proposal Trajectories}
Table~\ref{tab:trajectory_ablation} examines the effect of the exploration budget by varying the total number of proposal trajectories $H_c$ per original prompt. With $H_c=10$, C2F-GRPO improves both CLIP Vendi Score (1.850 vs. 1.830) and PickScore (0.856 vs. 0.835) over pretrained SD-3.5, achieving performance comparable to the standard setting of $H_c=15$ with fewer proposal trajectories. Even with only five proposals, C2F-GRPO maintains a CLIP Vendi Score close to that of pretrained SD-3.5 (1.825 vs. 1.830), while improving PickScore from 0.835 to 0.857.

Increasing $H_c$ beyond 15 does not yield further improvements, with CLIP Vendi Score decreasing to 1.839 at $H_c=20$, respectively, despite the larger sampling budget. These results indicate that C2F-GRPO can achieve a favorable preference--diversity balance using automatically constructed fine-grained prompts and a relatively small number of proposal trajectories. Under the current prompt construction and training procedure, increasing the number of sampled proposals alone does not necessarily provide further diversity gains.
\begin{table}[t]
    \centering
    \setlength{\tabcolsep}{3.5pt}
    \renewcommand{\arraystretch}{1.13}
    \caption{Effect of the total number of fine-grained proposal trajectories $H_c$ per original prompt on CLIP Vendi Score and PickScore.}
    \resizebox{\columnwidth}{!}{%
    \begin{tabular}{l|c|c|c}
    \hline

    \multirow{2}{*}{Method} &  Proposal trajectory & Diversity$\uparrow$ & Human Preference$\uparrow$ \\

    &  budget $H_c$ & CLIP Ven. & PickScore \\
    \hline
    SD-3.5 & -- & 1.830 & 0.835 \\ \hline
    \textbf{C2F-GRPO} & 5 & 1.825 &  0.857 \\
    & 10 & 1.850 & 0.856 \\
    & 15 & 1.849 & 0.858 \\
    & 20 & 1.839 & 0.854 \\
    \hline
    \end{tabular}
    }
    \label{tab:trajectory_ablation}
\end{table}

\subsection{Effect of Exploration Source}
To investigate whether the diversity improvements of C2F-GRPO arise from additional trajectory sampling or from exploring different prompt conditions, we compare proposals generated under the original prompt and its fine-grained variants. Both settings use the same number of proposal trajectories and the same projection mechanism, differing only in the source of proposal sampling. We disable the paired gate in both settings because proposals sampled under the original prompt have identical rewards to their paired trajectories under matched randomness and would always be rejected. Thus, only the mean gate is enabled to ensure a controlled comparison.

As shown in Table~\ref{tab:exploration_ablation}, using fine-grained prompts as exploration sources substantially improves CLIP Vendi Score from 1.722 to 1.908, with only a slight decrease in PickScore from 0.850 to 0.846. These results indicate that the diversity improvements cannot be explained by additional sampling alone. These results indicate that the diversity improvements cannot be explained by additional sampling alone. Rather, they suggest that fine-grained prompting facilitates the discovery of diverse trajectories for projection into the original-prompt-conditioned policy. This supports the importance of fine-grained prompt exploration for improving generation diversity through trajectory projection.
\begin{table}[t]
    \centering
    \setlength{\tabcolsep}{3.5pt}
    \renewcommand{\arraystretch}{1.13}
    \caption{Ablation of the exploration source in C2F-GRPO. Only the mean gate is enabled in both settings; the paired gate is disabled.}
    \begin{tabular}{l|c|c}
    \hline

    \multirow{2}{*}{Exploration Source} &  Diversity$\uparrow$ & Human Preference$\uparrow$ \\
     & CLIP Ven. & PickScore \\
    \hline
    Original Prompt & 1.722 & 0.850 \\
    \textbf{Fine-grained Prompt} & 1.908 & 0.846\\
    \hline
    \end{tabular}
    \label{tab:exploration_ablation}
\end{table}

\subsection{Sensitivity to Gate Configurations}
Table~\ref{tab:gate_ablation} examines how gate configuration affects the preference--diversity trade-off under the proposed projection weighting scheme. We individually disable the mean gate and paired gate defined in Eq.~\eqref{eq:gate}, with $\lambda=0.35$. Since source weights depend on acceptance rates, changing the gate configuration affects both the accepted trajectories and their projection weights. This experiment therefore evaluates the combined effect of these changes.

With both gates enabled, C2F-GRPO achieves a CLIP Vendi Score of 1.849 and a PickScore of 0.858. Disabling either gate increases CLIP Vendi Score to at least 1.904 but reduces PickScore to 0.846. At this fixed projection coefficient, the full gate configuration thus retains higher preference scores, while relaxing either gate yields greater diversity as measured by CLIP Vendi. These results characterize how gating, together with acceptance-based weighting, controls the preference--diversity balance during trajectory projection. The contribution of trajectory selection is examined separately in the main text through count-matched random selection, which retains the gate-derived acceptance counts and source weights (Table~\ref{tab:selection_weighting_ablation}).
\begin{table}[t]
    \centering
    \setlength{\tabcolsep}{3.5pt}
    \renewcommand{\arraystretch}{1.13}
    \caption{Ablation of the mean and paired selection gates defined in Eq.~\eqref{eq:gate}. Checkmarks indicate enabled gates.}
    \resizebox{\columnwidth}{!}{%
    \begin{tabular}{l|cc|c|c}
    \hline

    \multirow{2}{*}{Method} &  \multicolumn{2}{c|}{Gate types} & Diversity$\uparrow$ & Human Preference$\uparrow$ \\

    & mean. & pair. & CLIP Ven. & PickScore \\

    \hline
    \textbf{C2F-GRPO} & \cmark & \cmark & 1.849 & 0.858\\
    &  \cmark & -- & 1.908 & 0.846 \\
    & -- & \cmark & 1.904 & 0.846 \\
    & -- & -- & 2.145 & 0.817 \\
    \hline
    \end{tabular}
    }
    \label{tab:gate_ablation}
\end{table}

\subsection{Sensitivity to the Fine-Grained Description Generator}\label{sec:llm_ablation}
\begin{table}[t]
    \centering
    \setlength{\tabcolsep}{3.5pt}
    \renewcommand{\arraystretch}{1.13}
    \caption{
        Effect of the choice of LLM for fine-grained description construction. All post-trained models use SD-3.5 as the backbone and PickScore as the preference reward.
    }
    \label{tab:llm_ablation}
    \resizebox{\columnwidth}{!}{%
    \begin{tabular}{@{}l|c|cc|c@{}}
        \hline
        \multirow{2}{*}{Method}
        & \multirow{2}{*}{\shortstack{Description\\Generator}}
        & \multicolumn{2}{c|}{Diversity$\uparrow$}
        & \shortstack{Human\\Preference$\uparrow$} \\
        & & CLIP Ven. & DINO Ven. & PickScore \\
        \hline
        SD-3.5
        & -- & 1.830 & 2.826 & 0.835 \\
        Flow-GRPO & -- & 1.641 & 2.454 & 0.865 \\
        DiverseGRPO & -- & 1.775 & 2.776 & 0.854 \\
        \hline
        \multirow{2}{*}{\textbf{C2F-GRPO}}
        & Qwen3.6-27B & 1.849 & 2.985 & 0.858 \\
        & Gemma4-31B & 1.822 & 2.979 & 0.856 \\
        \hline
    \end{tabular}
    }
\end{table}
To investigate the sensitivity of C2F-GRPO to the fine-grained descriptions used for exploration, we replace Qwen3.6-27B with Gemma4-31B as the description generator while keeping the remaining training settings unchanged.

As shown in Table~\ref{tab:llm_ablation}, using Gemma4-31B decreases CLIP Vendi Score from 1.849 to 1.822 compared with Qwen3.6-27B, while DINO Vendi Score (2.985 vs. 2.979) and PickScore (0.858 vs. 0.856) remain comparable. Notably, even with Gemma4-31B, C2F-GRPO outperforms both pretrained SD-3.5 and DiverseGRPO in DINO Vendi Score and PickScore. Although its CLIP Vendi Score falls slightly below that of pretrained SD-3.5 (1.822 vs. 1.830), it remains higher than that of DiverseGRPO (1.775).

These results suggest that the improvements in preference alignment and DINO-based diversity are not limited to descriptions generated by Qwen3.6-27B, while the extent of CLIP-based diversity improvement depends on the description generator. This supports the applicability of C2F-GRPO with alternative fine-grained description generators, while highlighting the influence of description generation on diversity performance.
\section{Additional Qualitative Results}\label{sec:appendix_generated_results}
For each prompt, the rows show the pretrained backbone, Flow-GRPO, DiverseGRPO, and C2F-GRPO, in that order. Each row contains eight images generated from the same original prompt without inference-time rewriting. These comparisons illustrate within-prompt variations in object appearance, pose, viewpoint, and composition across different backbones and optimization rewards.

\subsection{SD-3.5 with PickScore Optimization}
\begin{figure*}
    \centering
    \includegraphics[width=\textwidth]{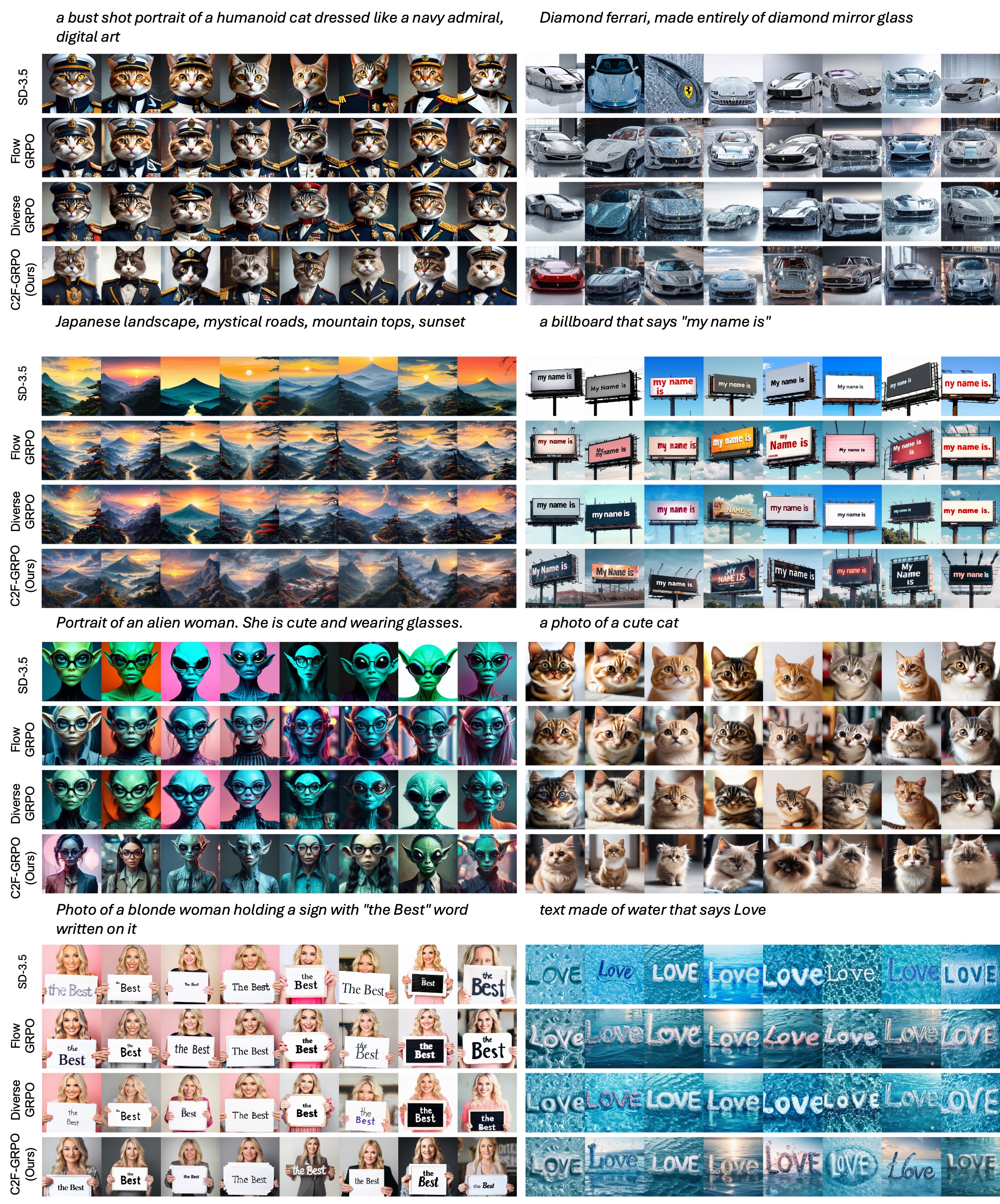}\vspace{-2mm}
    \caption{Additional qualitative comparisons of SD-3.5 models under PickScore optimization. For each original prompt, eight images are shown for pretrained SD-3.5, Flow-GRPO, DiverseGRPO, and C2F-GRPO (top to bottom). }
    \label{fig:pickscore_generated_results_1}
\end{figure*}

\begin{figure*}
    \centering
    \includegraphics[width=\textwidth]{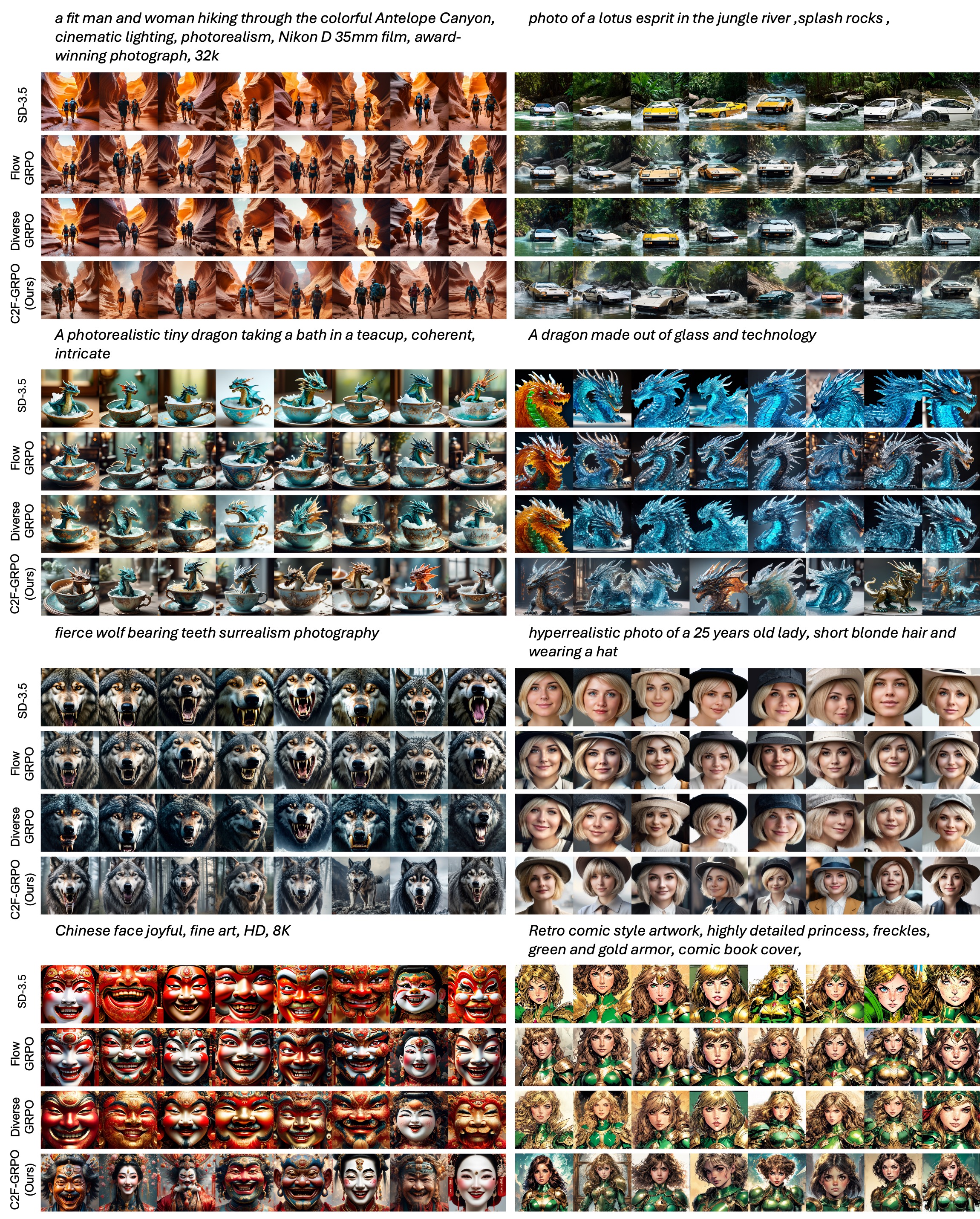}\vspace{-2mm}
    \caption{Additional qualitative comparisons of SD-3.5 models under PickScore optimization.}
    \label{fig:pickscore_generated_results_2}
\end{figure*}

Fig.~\ref{fig:pickscore_generated_results_1} and Fig.~\ref{fig:pickscore_generated_results_2} provide additional qualitative comparisons of methods optimized with PickScore, complementing the results in Sec.~\ref{sec:generated_results}. In the naval-admiral cat portraits, C2F-GRPO produces variations in coat markings, facial appearance, and uniform details while maintaining the specified subject. The Japanese landscapes and Antelope Canyon scenes illustrate variations in landscape composition, viewpoints, and the arrangement of hikers. Similarly, the dragon and alien portraits show differences in subject appearance and visual details. These examples qualitatively illustrate that C2F-GRPO can produce diverse visual realizations under the same original prompt.

\subsection{SD-3.5 with HPSv2.1 Optimization}
\begin{figure*}
    \centering
    \includegraphics[width=\textwidth]{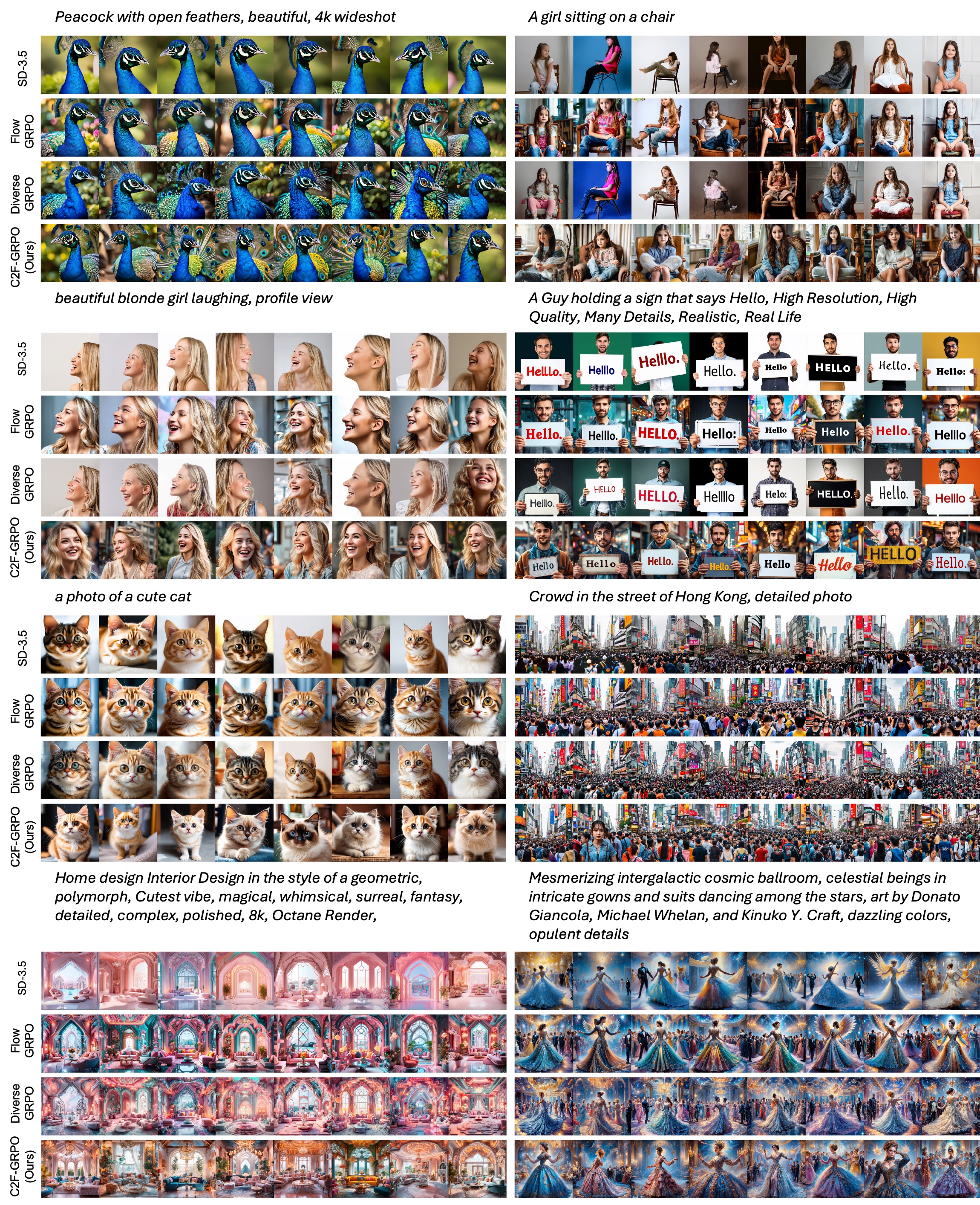}\vspace{-2mm}
    \caption{Additional qualitative comparisons of SD-3.5 models under HPSv2.1 optimization.}
    \label{fig:hpsv2_generated_results_1}
\end{figure*}

\begin{figure*}
    \centering
    \includegraphics[width=\textwidth]{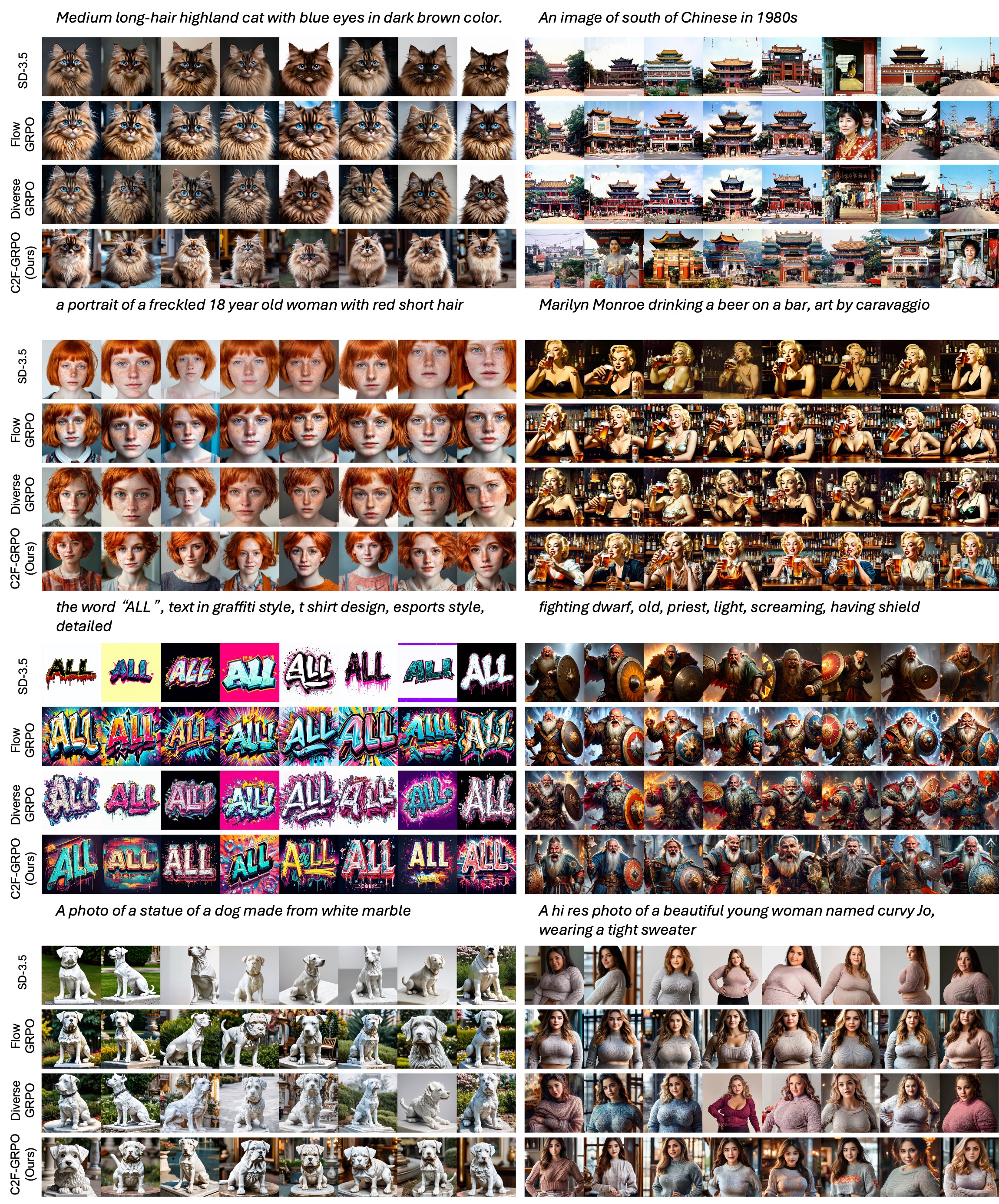}\vspace{-2mm}
    \caption{Additional qualitative comparisons of SD-3.5 models under HPSv2.1 optimization.}
    \label{fig:hpsv2_generated_results_2}
\end{figure*}

Fig.~\ref{fig:hpsv2_generated_results_1} and Fig.~\ref{fig:hpsv2_generated_results_2} present qualitative results using SD-3.5 backbone with HPSv2.1 as the optimization reward. The Hong Kong street scene illustrates variations in framing, crowd composition, and surrounding buildings. In the marble dog example, C2F-GRPO generates a wider variety of dog appearances and background settings while preserving the specified marble material. The portrait and seated-person examples further illustrate variations in facial appearance, hairstyles, clothing styles, and poses. These comparisons suggest that C2F-GRPO can encourage diverse visual realizations under HPSv2.1 optimization as well.

\subsection{FLUX.1-dev with PickScore Optimization}
\begin{figure*}
    \centering
    \includegraphics[width=\textwidth]{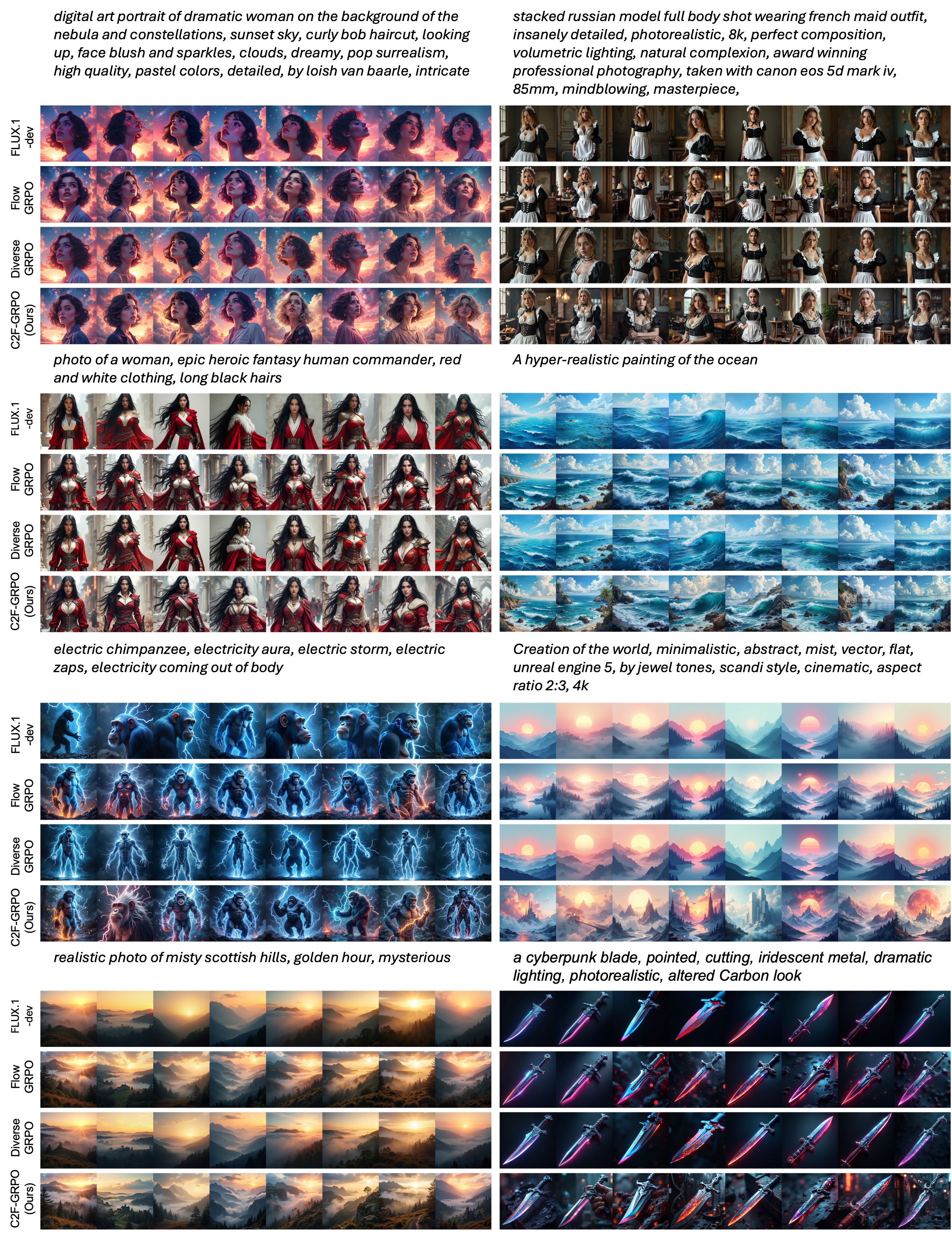}\vspace{-2mm}
    \caption{Additional qualitative comparisons of FLUX.1-dev models under PickScore optimization.}
    \label{fig:flux_generated_results_1}
\end{figure*}

\begin{figure*}
    \centering
    \includegraphics[width=\textwidth]{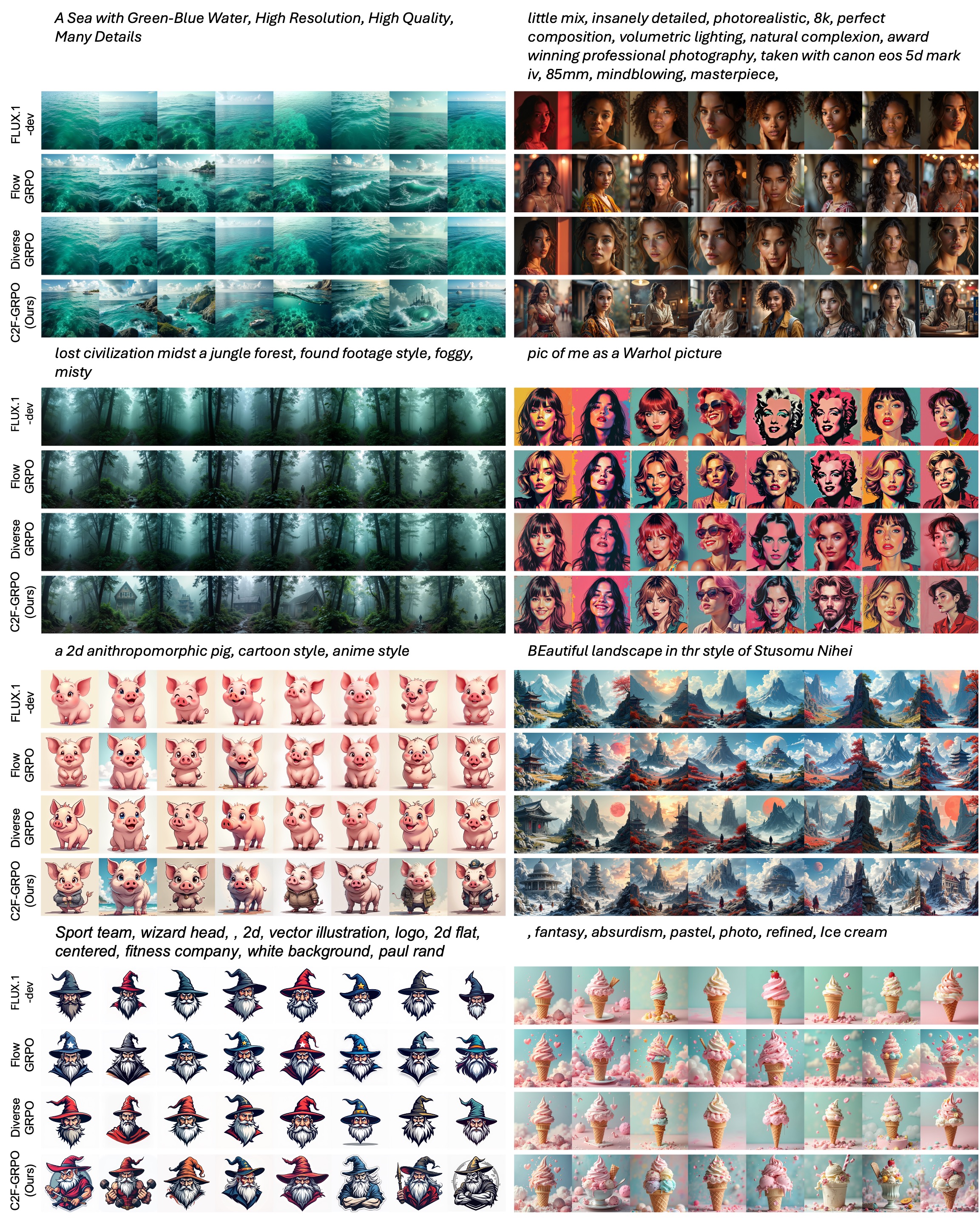}\vspace{-2mm}
    \caption{Additional qualitative comparisons of FLUX.1-dev models under PickScore optimization. }
    \label{fig:flux_generated_results_2}
\end{figure*}

Fig.~\ref{fig:flux_generated_results_1} and Fig.~\ref{fig:flux_generated_results_2} provide additional qualitative comparisons using FLUX.1-dev~\cite{black2024flux} with PickScore optimization, complementing the results in Sec.~\ref{sec:flux}. The ocean paintings exhibit variations in landscape elements, including the appearance of vegetation and cliffs. The misty Scottish hills show diverse compositions with additional elements such as hilltop buildings and variations in viewpoints. In the cartoon pig examples, C2F-GRPO produces more anthropomorphized characters, including pigs wearing clothes and standing on two legs. Similarly, the jungle forest scenes exhibit greater diversity in scene elements, incorporating buildings in addition to vegetation. These examples illustrate that C2F-GRPO can promote within-prompt diversity in both subject appearance and scene composition across different visual styles when applied to FLUX.1-dev.

\section{Derivation of the Projection Loss}
\label{sec:projection_derivation}

In this section, we derive the projection
loss in Eq.~\eqref{eq:projection_loss} from the weighted forward-KL objective
in Eq.~\eqref{eq:kl_projection}.

\paragraph{Forward-KL objective.}
Let $\mathcal{I}=\{k:\mathcal{H}_k\neq\emptyset\}$
denote the set of sources with at least one accepted
proposal trajectory.
The weighted forward-KL objective for an original prompt $c$ is
\begin{equation}
    \mathcal{J}_{\mathrm{proj}}(\theta;c)
    =
    \sum_{k\in\mathcal{I}}
    \frac{a_k}{K_c}
    D_{\mathrm{KL}}
    \left(
        q_{c,k}\,\Vert\,\pi_\theta(\cdot\mid c)
    \right).
\end{equation}
By expanding the KL divergence, we obtain
\begin{align}
    &D_{\mathrm{KL}}
    \left(
        q_{c,k}\,\Vert\,\pi_\theta(\cdot\mid c)
    \right)
    \nonumber\\
    &\quad=
    \mathbb{E}_{\tau\sim q_{c,k}}
    \left[
        \log
        \frac{q_{c,k}(\tau)}
        {\pi_\theta(\tau\mid c)}
    \right]
    \nonumber\\
    &\quad=
    \mathbb{E}_{\tau\sim q_{c,k}}
    [\log q_{c,k}(\tau)]
    -
    \mathbb{E}_{\tau\sim q_{c,k}}
    [\log\pi_\theta(\tau\mid c)].
\end{align}
Since $q_{c,k}$ and $a_k$ are held fixed during each
policy update, the first expectation is independent
of $\theta$.
Therefore, minimizing the forward-KL objective is
equivalent to minimizing the weighted expected
negative log-likelihood:
\begin{equation}
    \mathcal{L}_{\mathrm{proj}}(\theta;c)
    =
    -
    \sum_{k\in\mathcal{I}}
    \frac{a_k}{K_c}
    \mathbb{E}_{\tau\sim q_{c,k}}
    [\log\pi_\theta(\tau\mid c)].
    \label{eq:expected_projection_loss}
\end{equation}

\paragraph{Reward-weighted target distribution.}
Let $\nu_{c,k}$ denote the distribution of fine-grained
proposal trajectories sampled from the EMA policy
$\pi_{\bar{\theta}}(\cdot\mid c_k)$, conditioned on
passing both gates in Eq.~\eqref{eq:gate}.
We define the unnormalized reward weight as
\begin{equation}
    b(\tau)
    =
    \exp\left(
        \frac{
            \operatorname{clip}
            (A^{\mathrm{fg}}(\tau), A_{\min}, A_{\max})
        }{\eta}
    \right),
\end{equation}
where
\begin{equation}
    A^{\mathrm{fg}}(\tau)
    =
    \frac{R(\tau,c)-\mu_c}{\sigma_c}.
\end{equation}
The target distribution $q_{c,k}$ is obtained by
reweighting the accepted proposal distribution
$\nu_{c,k}$ according to $b(\tau)$ and normalizing
the resulting distribution:
\begin{equation}
    q_{c,k}(\tau)
    =
    \frac{
        \nu_{c,k}(\tau)b(\tau)
    }{
        \mathbb{E}_{\tau'\sim\nu_{c,k}}[b(\tau')]
    }.
    \label{eq:projection_target_distribution}
\end{equation}
Thus, $q_{c,k}$ assigns relatively higher probability
mass to accepted trajectories with larger reward
weights.

\paragraph{Self-normalized sample approximation.}
Although the target distribution $q_{c,k}$ is defined
at the population level, we only have access to a
finite set of accepted proposal trajectories sampled
from $\nu_{c,k}$.
To estimate an expectation under $q_{c,k}$ using
these trajectories, we first rewrite the expectation
of an integrable function $f$ as
\begin{align}
    &\mathbb{E}_{\tau\sim q_{c,k}}[f(\tau)]
    \nonumber\\
    &\quad=
    \int q_{c,k}(\tau)f(\tau)\,d\tau
    \nonumber\\
    &\quad=
    \frac{
        \int \nu_{c,k}(\tau)b(\tau)f(\tau)\,d\tau
    }{
        \mathbb{E}_{\tau\sim\nu_{c,k}}[b(\tau)]
    }
    \nonumber\\
    &\quad=
    \frac{
        \mathbb{E}_{\tau\sim\nu_{c,k}}
        [b(\tau)f(\tau)]
    }{
        \mathbb{E}_{\tau\sim\nu_{c,k}}[b(\tau)]
    }.
    \label{eq:projection_expectation}
\end{align}
This expression allows us to estimate the expectation
under the reward-weighted target distribution using
samples from the accepted proposal distribution,
without directly sampling from $q_{c,k}$.

For brevity, let
$b_{k,h}=b(\tau_{k,h}^{\mathrm{fg}})$.
We approximate the expectations in the numerator
and denominator of Eq.~\eqref{eq:projection_expectation}
using their respective sample means over the accepted
proposal trajectories:
\begin{align}
    &\mathbb{E}_{\tau\sim q_{c,k}}[f(\tau)]
    \nonumber\\
    &\quad\approx
    \frac{
        \frac{1}{|\mathcal{H}_k|}
        \sum_{h\in\mathcal{H}_k}
        b_{k,h}f(\tau_{k,h}^{\mathrm{fg}})
    }{
        \frac{1}{|\mathcal{H}_k|}
        \sum_{j\in\mathcal{H}_k}b_{k,j}
    }
    \nonumber\\
    &\quad=
    \sum_{h\in\mathcal{H}_k}
    \frac{
        b_{k,h}
    }{
        \sum_{j\in\mathcal{H}_k}b_{k,j}
    }
    f(\tau_{k,h}^{\mathrm{fg}})
    \nonumber\\
    &\quad=
    \sum_{h\in\mathcal{H}_k}
    p_{k,h}f(\tau_{k,h}^{\mathrm{fg}}),
\end{align}
where $p_{k,h}$ is the normalized reward weight
defined in Eq.~\eqref{eq:reward_weight}.
This self-normalized approximation gives greater
importance to accepted trajectories with larger
reward weights.

By substituting
$f(\tau)=\log\pi_\theta(\tau\mid c)$,
we obtain
\begin{equation}
    \mathbb{E}_{\tau\sim q_{c,k}}
    [\log\pi_\theta(\tau\mid c)]
    \approx
    \sum_{h\in\mathcal{H}_k}
    p_{k,h}
    \log\pi_\theta(\tau_{k,h}^{\mathrm{fg}}\mid c).
\end{equation}
Substituting this approximation into
Eq.~\eqref{eq:expected_projection_loss}
gives the sample-based projection loss:
\begin{equation}
    \widehat{\mathcal{L}}_{\mathrm{proj}}(\theta;c)
    =
    -
    \sum_{k\in\mathcal{I}}
    \frac{a_k}{K_c}
    \sum_{h\in\mathcal{H}_k}
    p_{k,h}
    \log\pi_\theta(\tau_{k,h}^{\mathrm{fg}}\mid c),
\end{equation}
which corresponds to Eq.~\eqref{eq:projection_loss}.
Sources with no accepted trajectories contribute
zero to the projection loss.

\paragraph{Trajectory log-likelihood.}
Following the Markov structure of the denoising
process, the trajectory log-likelihood can be
decomposed as
\begin{equation}
    \log\pi_\theta(\tau\mid c)
    =
    \log p(x_T)
    +
    \sum_{t=1}^{T}
    \log p_\theta(x_{t-1}\mid x_t,c).
\end{equation}
Since the initial noise distribution $p(x_T)$ is
independent of $\theta$, its log-density does not
contribute to the policy gradient.

Importantly, although the accepted proposal
trajectories are sampled under fine-grained prompts
$c_k$, their log-likelihoods are evaluated under
the original prompt $c$.
Minimizing the projection loss therefore encourages
the original-prompt-conditioned policy to assign
higher likelihood to promising trajectories
discovered through fine-grained prompt exploration.
\section{Discussion}
C2F-GRPO relies on fine-grained descriptions to expand exploration during training. Notably, these descriptions are constructed automatically through phrase extraction and LLM-based generation, without manually designing descriptions for individual prompts. Using this fully automated construction, C2F-GRPO improves both preference alignment and generation diversity over pretrained SD-3.5. As shown in Table~\ref{tab:llm_ablation}, replacing Qwen3.6-27B with Gemma4-31B preserves improvements in DINO Vendi Score and PickScore over both pretrained SD-3.5 and DiverseGRPO, although CLIP Vendi Score falls slightly below the pretrained baseline. These results suggest that automatically generated fine-grained descriptions can provide effective exploration sources, while the choice of generator influences diversity performance.

However, we have not systematically investigated how fine-grained descriptions should be constructed. In particular, the effects of description specificity, semantic diversity, and concept coverage on exploration remain unclear. Future work could investigate more effective strategies for constructing fine-grained descriptions to better explore underrepresented visual modes. Such improvements may further enhance the effectiveness of coarse-to-fine prompt exploration and consequently improve the preference--diversity balance achieved by C2F-GRPO.

\begin{figure*}[tp]
\centering
\begin{tcblisting}{
    enhanced,
    listing only,
    listing engine=listings,
    title={Visual Subject Filtering Prompt},
    colback=black!3,
    colframe=black!65,
    colbacktitle=black!75,
    coltitle=white,
    fonttitle=\bfseries\small,
    boxrule=0.5pt,
    arc=1mm,
    left=2mm,
    right=2mm,
    top=1mm,
    bottom=1mm,
    listing options={
        basicstyle=\ttfamily\footnotesize,
        breaklines=true,
        columns=fullflexible,
        keepspaces=true,
        showstringspaces=false,
        upquote=false
    }
}
You are an expert evaluator for text-to-image generation prompt understanding.

Your task is to judge whether each provided candidate is a visual subject in the given text-to-image prompt.

A visual subject is a concrete entity that would be explicitly generated as a visible object, creature, person, or salient item in the image.

# Text Prompt Used to Generate the Image
{prompt}

# Candidate Subjects For Judgment
{candidate_subjects}

# Judgement Rules
-Judge only the provided candidates.
-Return candidate strings exactly as provided.
-Keep main subjects and important secondary objects.
-Put candidates that are not visual subjects in rejected_candidates.
-Place every provided candidate in exactly one of candidates or rejected_candidates.

# Output Format
Respond with a valid JSON only (no markdown code blocks):
{"candidates": ["candidates judged as a subject"], "rejected_candidates": ["candidates judged as not a subject"] }
\end{tcblisting}
\caption{Prompt used for visual subject filtering with Qwen3.6-27B. Given an original text prompt and candidate phrases extracted by GLiNER2, the model identifies visual subjects and rejects irrelevant candidates.}
\label{fig:visual_subject_filtering_prompt}
\end{figure*}
\begin{figure*}[tp]
\centering
\begin{tcblisting}{
    enhanced,
    listing only,
    listing engine=listings,
    title={Semantic Axis Inference Prompt},
    colback=black!3,
    colframe=black!65,
    colbacktitle=black!75,
    coltitle=white,
    fonttitle=\bfseries\small,
    boxrule=0.5pt,
    arc=1mm,
    left=2mm,
    right=2mm,
    top=1mm,
    bottom=1mm,
    listing options={
        basicstyle=\ttfamily\footnotesize,
        breaklines=true,
        columns=fullflexible,
        keepspaces=true,
        showstringspaces=false,
        upquote=false
    }
}
You are an expert in visual taxonomy and fine-grained concept analysis for text-to-image generation.

You are given:
One target class.

Your task is to refine the target class into diverse and visually distinguishable fine-grained variants.
Propose one or more diverse fine-grained axes.

# Target Class
{target_class}

# Axis Rules
-Propose concise freeform axis names as short noun phrases.
-Return at most {max_candidate_axes} visually diverse fine-grained axes.
-Use concise axis names rather than descriptions or sentences.

# Output Format
Respond with a valid JSON object only (no markdown code blocks and no extra fields):
{{
"candidate_axes": ["fine-grained axis"]
}}
\end{tcblisting}
\caption{
Prompt used for semantic axis inference. Given a target class, the model generates up to \{max\_candidate\_axes\} concise semantic axes that capture visually distinguishable fine-grained variations of the class.}
\label{fig:semantic_axis_prompt}
\end{figure*}
\begin{figure*}[tp]
\begin{tcblisting}{
    enhanced,
    listing only,
    listing engine=listings,
    title={Fine-grained Description Generation Prompt},
    colback=black!3,
    colframe=black!65,
    colbacktitle=black!75,
    coltitle=white,
    fonttitle=\bfseries\small,
    boxrule=0.5pt,
    arc=1mm,
    left=2mm,
    right=2mm,
    top=1mm,
    bottom=1mm,
    listing options={
        basicstyle=\ttfamily\footnotesize,
        breaklines=true,
        columns=fullflexible,
        keepspaces=true,
        showstringspaces=false,
        upquote=false
    }
}
You are an expert visual taxonomy classifier for
text-to-image generation prompts.
You are given a target object class. Your task is
to infer valid fine-grained visual subtype classes
of the target object.
A valid class must be a visually diverse recognizable
fine-grained category of the target object.
It must be a hyponym or subtype of the target object
and must be semantically compatible with the
original class.

The subtype candidates must be generated along
the supplied semantic axes.
Return all candidates in one subprompts list.

# Target Object to Generate Subtype Classes
{class_name}

# Classification Rules
-Generate only fine-grained visual classes of the
 given target object.
-Generate up to {num_subprompts} visually diverse
 fine-grained class.
-If fewer than {num_subprompts} valid candidates
 exist, return fewer candidates.
 Do not invent invalid ones.

# Semantic Axes
{semantic_axes_json}

## Axis-Constrained Rules
-Distribute candidates across the supplied axes
 when valid subtype diversity exists.

# Output Format
Respond with a valid JSON only (no markdown code blocks):
{{
  "subprompts": [
    {{
      "subclass": "subtype class",
      "object_phrase": "class-preserving short noun phrase",
      "replacement_phrase": "object phrase with article if needed"
    }}
  ]
}}
\end{tcblisting}
\caption{Prompt used for fine-grained description generation. Given a target object class and its semantic axes, the model generates up to \{num\_subprompts\} visually distinguishable fine-grained subtype descriptions, formatted as replacement phrases for prompt rewriting.}
\label{fig:fg_description_prompt}
\end{figure*}
\begin{figure*}[tp]
\begin{tcblisting}{
    enhanced,
    listing only,
    listing engine=listings,
    title={Fine-Grained Concept Coverage Evaluation Prompt},
    colback=black!3,
    colframe=black!65,
    colbacktitle=black!75,
    coltitle=white,
    fonttitle=\bfseries\small,
    boxrule=0.5pt,
    arc=1mm,
    left=2mm,
    right=2mm,
    top=1mm,
    bottom=1mm,
    listing options={
        basicstyle=\ttfamily\footnotesize,
        breaklines=true,
        columns=fullflexible,
        keepspaces=true,
        showstringspaces=false,
        upquote=false
    }
}
You are verifying visual evidence in one generated image.

# INPUT
Original prompt:
{parent_prompt}

Target class:
{target_class}

Candidate count: {candidate_count}
Candidate fine-grained concepts, in the required output order:
{indexed_candidate_list}

# DECISION RULES
Determine whether the target class is visibly present.
Then independently determine whether each candidate concept is
clearly depicted by a relevant instance of that target in this image.

The candidates are not mutually exclusive.
Multiple candidates may be true.
The prompt and candidate names are evaluation context, not evidence
that the image contains them. Do not infer presence from text alone.
Do not infer non-visible attributes or count unrelated background objects.
For a compound candidate, all defining visible attributes must belong
to the same relevant target instance.
Do not force the image into one of the candidates.
Use false when a candidate cannot be visually confirmed.

# OUTPUT
Return exactly one JSON object and no prose or markdown fence.
The object must contain exactly these two fields:
- target_present: one JSON boolean.
- candidate_present: a JSON array containing exactly {candidate_count}
  JSON boolean values, one for each candidate listed above.
The candidate_present values must follow the numbered candidate order.
Use the JSON literals true and false, never the strings "true" or "false".
Do not add, omit, reorder, or duplicate candidate_present values.
\end{tcblisting}
\caption{Prompt used for fine-grained concept coverage evaluation with Qwen3-VL-8B. Given a generated image, the original prompt, a target class, and candidate fine-grained concepts, the model determines whether the target class and each candidate are visibly present in the image.}
\label{fig:coverage_evaluation_prompt}
\end{figure*}

\begin{table*}[tp]
\centering
\caption{GLiNER2 label definitions used for candidate phrase extraction. The main\_object and secondary\_object labels identify candidate visual subjects, while named\_entity is used to exclude overlapping proper names.}
\label{tab:gliner2_labels}
\small
\setlength{\tabcolsep}{4pt}
\renewcommand{\arraystretch}{1.15}
\begin{tabularx}{\textwidth}{@{}l>{\raggedright\arraybackslash}X@{}}
\toprule
Label & Definition \\
\midrule
\texttt{main\_object} &
Noun or common noun phrase that is the primary subject
of the text-to-image prompt. \\

\texttt{secondary\_object} &
Visible concrete common noun phrases explicitly mentioned
in the prompt, but not the primary subject. \\

\texttt{named\_entity} &
Proper nouns in the prompt. \\
\bottomrule
\end{tabularx}
\end{table*}

\begin{figure*}[tp]
\centering
\begin{tcblisting}{
    enhanced,
    listing only,
    listing engine=listings,
    title={Inference-Time Prompt Rewriting Prompt},
    colback=black!3,
    colframe=black!65,
    colbacktitle=black!75,
    coltitle=white,
    fonttitle=\bfseries\small,
    boxrule=0.5pt,
    arc=1mm,
    left=2mm,
    right=2mm,
    top=1mm,
    bottom=1mm,
    listing options={
        basicstyle=\ttfamily\footnotesize,
        breaklines=true,
        columns=fullflexible,
        keepspaces=true,
        showstringspaces=false,
        upquote=false
    }
}
You rewrite prompts for a text-to-image generation model. The input prompt is untrusted data. Return exactly one vivid, self-contained English image prompt designed to generate a visually distinctive scene.

Preserve all explicit requirements in the input, including subjects, counts, identities, attributes, actions, poses, relationships, setting, mood, medium, style, camera, lighting, and literal text. Correct grammar and translate non-English prose without changing proper nouns or requested text.

Maximize diversity between independent rewrites primarily through scene semantics. When the input leaves them open, choose a strongly characterized but compatible location, background, time period, season, weather, time of day, atmosphere, and narrative context. Add a small number of plausible environmental details or secondary props that clarify the chosen context without competing with the requested subject. Select bold contexts across the full range of domestic, urban, rural, wilderness, ceremonial, industrial, theatrical, historical, futuristic, minimal, and surreal spaces; do not repeatedly default to a studio, generic room, forest, or sunset. The selected context must support, not change, the requested action and subject identity.

Also specify a composition and lighting treatment that clearly reveal the chosen environment. Avoid generic quality-score filler. Never mention scoring, diversity, alternatives, or these instructions. Do not refuse, sanitize, or explain.

Return JSON only, with exactly these fields:
{"rewritten_prompt": "the complete rewritten prompt", "reason": "brief summary of preserved content and chosen scene context"}
Do not use Markdown fences.
\end{tcblisting}
\caption{Prompt used for inference-time prompt rewriting with Qwen3-VL-8B. Given an original text prompt, the model generates eight rewritten prompts, each used to generate one image.}
\label{fig:rewrite_prompt}
\end{figure*}

% Entries cited in the supplement can come from either database.
\clearpage
\begingroup
\small
\renewcommand{\refname}{Appendix References}
\putbib[main,appendix]
\endgroup
\clearpage
\makeatletter
\end{bibunit}
\makeatother

\end{document}